\documentclass[10pt,twocolumn,letterpaper]{article}

\usepackage[pagenumbers]{cvpr}

\ifdefined\pdfminorversion
  \ifnum\pdfminorversion<7
  \fi
\fi

\usepackage{cuted} %

\usepackage{currfile} %

\usepackage{caption} %
\usepackage{multirow} %
\usepackage{float} %
\usepackage{placeins} %
\usepackage{algorithm}
\usepackage{algpseudocode}
\algrenewcommand\algorithmicrequire{\textbf{Require:}}
\algrenewcommand\algorithmicensure{\textbf{Ensure:}}
\algrenewcommand\alglinenumber[1]{\footnotesize #1:}
\algrenewcommand\algorithmiccomment[1]{\hspace{0.5em}\textcolor{gray}{\footnotesize\%~#1}}

\usepackage{microtype}

\DeclareMathOperator*{\argmax}{arg\,max}
\DeclareMathOperator*{\argmin}{arg\,min}

\definecolor{cvprblue}{rgb}{0.21,0.49,0.74}
\usepackage[hypertexnames=false,pagebackref,breaklinks,colorlinks,allcolors=cvprblue]{hyperref}

\def\confName{CVPR}
\def\confYear{2027}

\title{Observation-Supported Geometry for Visual Localization with\\
3D Gaussian Splatting}

\author{%
  Zhaopeng Ma\textsuperscript{1}\quad
  Yaning Zhang\textsuperscript{1}\quad
  Wanlong Yu\textsuperscript{1}\quad
  Yufan Zhang\textsuperscript{1}\\
  Pu Wang\textsuperscript{1}\quad
  Jungang Yang\textsuperscript{1}\quad
  Longguang Wang\textsuperscript{2}\quad
  Yingqian Wang\textsuperscript{1}\thanks{Corresponding author.}\\[3pt]
  {\normalsize\textsuperscript{1}National University of Defense Technology\qquad
   \textsuperscript{2}Aviation University of Air Force}\\
  {\small\ttfamily mazhaopeng@nudt.edu.cn, wangyingqian16@nudt.edu.cn}%
}

\begin{document}
\setcounter{footnote}{1}%
\maketitle

\newlength{\firstpageTextFloatSep}
\setlength{\firstpageTextFloatSep}{\textfloatsep}
\setlength{\textfloatsep}{12pt}
\AddToHookNext{shipout/after}{%
  \global\textfloatsep=\firstpageTextFloatSep
}
\suppressfloats[t]
\begin{figure}[t]
  \centering
  \captionsetup[subfigure]{justification=centering,singlelinecheck=false}
  \begin{subfigure}{\linewidth}
    \centering
    \includegraphics[width=\linewidth]{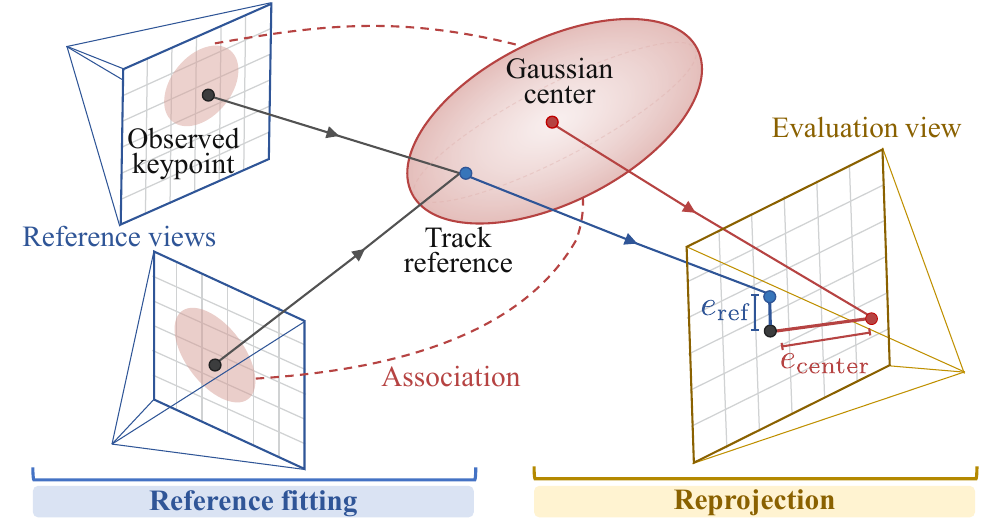}
    \caption{Reference fitting and reprojection}
    \label{fig:rendering_coordinate_mismatch}
  \end{subfigure}
  \par\medskip
  \begin{subfigure}{\linewidth}
    \centering
    \includegraphics[width=\linewidth]{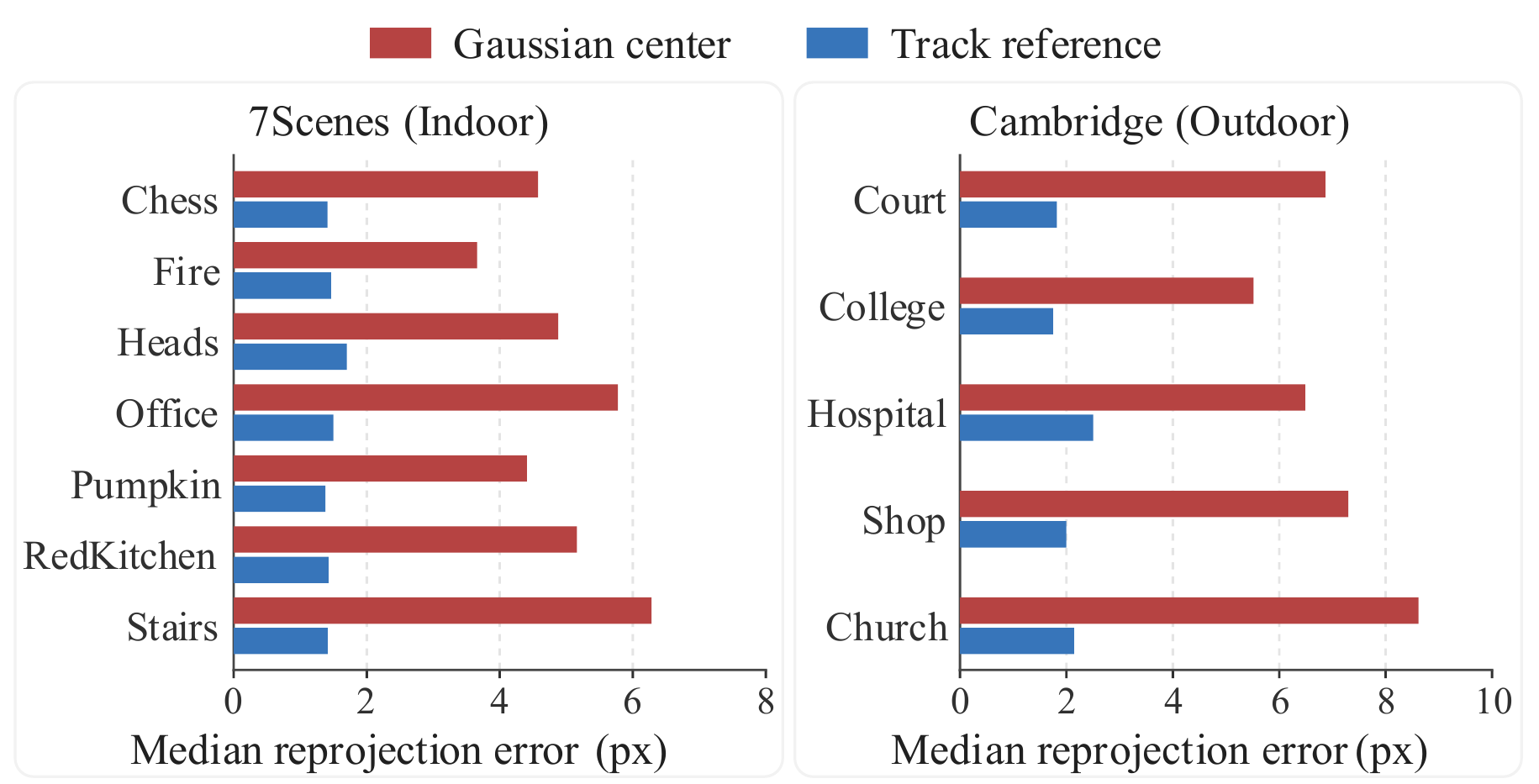}
    \caption{Reprojection errors on evaluation views}
    \label{fig:indoor_outdoor_reprojection}
  \end{subfigure}
  \caption{
    \textbf{Illustration of the coordinate-observation mismatch of Gaussian-center landmarks.}
    (a) A track reference fitted from reference views and the associated Gaussian center are reprojected into an evaluation view, with reprojection errors $e_{\mathrm{ref}}$ and $e_{\mathrm{center}}$, respectively.
    (b) Median reprojection errors of Gaussian centers and track references on the 7Scenes dataset~\cite{shotton2013scene} and the Cambridge Landmarks  dataset~\cite{kendall2015posenet}.
    }
  \label{fig:abstract_scene}
\end{figure}

\begin{abstract}
Visual localization aims to estimate the camera pose of a query image in a known scene. Recent
approaches based on 3D Gaussian Splatting (3DGS) enable visual localization through efficient
rendering and feature-based correspondences. To establish 2D-3D correspondences, these methods
typically associate descriptors with Gaussian primitives and use their centers as landmark
coordinates. However, Gaussian primitives have spatially extended projections and contribute to
multiple pixels under $\alpha$-blending. Consequently, their centers may deviate from the 3D
positions supported by associated multi-view feature observations. This mismatch can introduce
geometric bias even with correct feature associations.
In this paper, we propose ObsGS-Loc, a visual localization framework built on
observation-supported geometry. For pose initialization, we use Gaussian rendering
contributions to group feature observations across training views. Robust multi-view estimation
yields geometrically consistent landmark coordinates and their verified supports. We aggregate
descriptors over these supports to construct a persistent landmark map for initial pose
estimation. For pose refinement, we match the full query feature set to nearby virtual
reference views. Joint 2D featuremetric adjustment and reference-ray fitting yield
query-conditioned 2D-3D correspondences beyond the initial PnP inliers, without relying on
rendered-depth lifting. Experiments on 7Scenes, 12Scenes, and Cambridge Landmarks demonstrate
that ObsGS-Loc achieves state-of-the-art localization accuracy.
Code is available at \url{https://github.com/zhpma/ObsGS-Loc}.
\end{abstract}

\section{Introduction}
\label{sec:introduction}

Given a query image, visual localization aims to estimate
the camera's six-degree-of-freedom (6-DoF) pose in the
coordinate frame of a known scene~\cite{sattler2018benchmarking}.
Accurate visual localization is essential for various applications, including augmented reality~\cite{ventura2014global}, autonomous robotics~\cite{sarlin2018leveraging}, autonomous driving~\cite{sattler2018benchmarking}, and UAV navigation~\cite{kinnari2022season}.

To achieve visual localization, structure-based localization methods~\cite{sarlin2019coarse} typically match query
features to 3D landmarks reconstructed from multi-view
observations using structure from
motion (SfM)~\cite{schonberger2016sfm}.
More recently, 3D Gaussian Splatting (3DGS)~\cite{kerbl2023gaussians}
represents scenes with explicit Gaussian primitives, enabling efficient novel-view synthesis.
These
primitives can also serve as landmarks for feature-based
localization~\cite{zhai2025splatloc,sidorov2025gsplatloc,huang2025stdloc,gu2026ulfloc}.
Existing methods improve Gaussian-associated descriptors through scene-specific learning~\cite{zhai2025splatloc}, feature distillation~\cite{sidorov2025gsplatloc}, or geometry-weighted multi-view fusion~\cite{gu2026ulfloc}.
In addition to improving descriptor quality, 2D-3D matching is further enhanced by supervising keypoint detection with projected Gaussian centers~\cite{huang2025stdloc} or splitting primitives to reduce matching ambiguity~\cite{lee2026splitgsloc}.
Across these methods, selected or split Gaussian centers remain the 3D landmark coordinates used for localization.

However, Gaussian centers often deviate from the 3D positions supported by their
associated feature observations. Due to their spatially extended projections,
Gaussian primitives can contribute substantially to the pixel at a keypoint location
under
$\alpha$-blending even when their centers project away from the keypoint
location~\cite{kerbl2023gaussians}.
As illustrated in Fig.~\ref{fig:abstract_scene}(a),
we independently fit a track reference using the reference views.
We then project the track reference and the Gaussian center associated with the same track into a held-out evaluation view, and measure both reprojection errors relative to the same observed keypoint
(see Supplementary Sec.~\ref{app:cross_scene_reprojection_consistency}).
Fig.~\ref{fig:abstract_scene}(b) shows that
rendering-associated Gaussian centers consistently
incur substantially higher reprojection errors than
track references on 7Scenes~\cite{shotton2013scene}
and Cambridge Landmarks~\cite{kendall2015posenet}.
These results confirm the coordinate-observation mismatch underlying Gaussian-center landmarks.

To address this mismatch, we propose ObsGS-Loc, an observation-supported
geometry framework that uses 3DGS for feature association and
virtual-reference rendering, while deriving localization
geometry from image observations.
For pose initialization, Gaussian
rendering contributions group training features into candidate observation
pools, from which robust multi-view estimation yields geometrically
consistent landmark coordinates and verified supports. We aggregate
descriptors over the same supports to construct a persistent landmark map,
which provides 2D-3D correspondences for initial pose estimation.
To further refine the pose, we match query features with virtual reference
views rendered at translated camera poses. We then construct query-conditioned
2D-3D correspondences through joint 2D featuremetric adjustment
and reference-ray fitting, without relying on rendered-depth lifting.
These correspondences extend beyond the
initial PnP inliers and provide geometric constraints for pose-only
refinement.

Overall, our contributions are summarized as follows:
\begin{itemize}
  \item We identify and quantify the mismatch between Gaussian centers and the 3D positions supported by multi-view feature observations, revealing potential geometric bias when Gaussian centers are used as landmarks.

  \item  We propose ObsGS-Loc, a unified localization framework that estimates persistent landmarks from registered training views for pose initialization and constructs query-conditioned 3D points from rendered reference views for pose refinement.

  \item Extensive experiments on 7Scenes, 12Scenes, and Cambridge Landmarks demonstrate state-of-the-art localization accuracy and robustness under reduced map capacity.
\end{itemize}

\section{Related Work}
\label{sec:related_work}

\subsection{Scene Representations for Visual Localization}

Visual localization relies on scene representations ranging from
sparse geometric maps to learned and renderable models.
Structure-based methods~\cite{sarlin2019coarse} use sparse 3D landmarks reconstructed by SfM~\cite{schonberger2016sfm}
for query-to-map feature matching.
For regression-based localization, scene-coordinate networks
~\cite{brachmann2023ace,wang2024glace} encode scene geometry,
while Marepo~\cite{chen2024marepo} regresses poses from
predicted scene-coordinate maps and camera intrinsics.
Renderable representations additionally support novel-view
synthesis.
Neural radiance fields (NeRFs)~\cite{mildenhall2020nerf}
model continuous density and radiance fields, enabling feature
matching~\cite{zhou2024nerfmatch} and inverse-rendering
pose refinement~\cite{lin2021inerf,zhao2024pnerfloc}.
3DGS~\cite{kerbl2023gaussians} represents scenes using explicit Gaussian primitives and supports efficient rasterization, enabling landmark-based matching and rendering-guided pose refinement.

\subsection{Gaussian Landmarks for Visual Localization}

In 3DGS-based localization, Gaussian primitives commonly
serve as landmarks for 2D-3D matching
and camera pose estimation.
Scene-specific optimization learns landmark descriptors
for direct 2D-3D matching~\cite{zhai2025splatloc,sidorov2025gsplatloc},
while ULF-Loc~\cite{gu2026ulfloc} aggregates training-view
features for Gaussians selected by keypoint consensus.
To mitigate correspondence ambiguity from Gaussian spatial extent,
SplitGS-Loc~\cite{lee2026splitgsloc}
combines primitive splitting with multi-view feature aggregation.
On the query side, STDLoc~\cite{huang2025stdloc}
supervises a scene-specific keypoint detector with
projected landmark centers.
These methods directly use selected or split Gaussian
centers as 3D landmark coordinates.
In contrast, our ObsGS-Loc uses rendering contributions
to associate multi-view observations and estimates
landmark coordinates from geometrically verified
observations.

\subsection{Rendering-Guided Camera Pose Refinement}

Rendering-guided pose refinement leverages synthesized
views to improve initial camera poses.
Appearance alignment minimizes query-to-rendering
errors~\cite{botashev2024gsloc,sidorov2025gsplatloc,sun2023icomma},
while GSFFs~\cite{pietrantoni2025gsffs} aligns rendered
feature or segmentation maps with the query.
For geometric refinement, rendered depth lifts matched
reference pixels into 3D for PnP
estimation~\cite{liu2025gscpr,lee2025gsfeatloc,huang2025stdloc,gu2026ulfloc}.
SplatHLoc~\cite{tao2026splathloc} combines virtual-view
retrieval with hybrid coarse-to-fine matching and depth lifting.
UGS-Loc~\cite{kong2026rethinking} addresses pose-prior and
geometric uncertainty through Monte Carlo pose sampling
and Fisher-information-guided correspondence sampling
in PnP-RANSAC.
GS-SMC~\cite{hao2026gssmc} optimizes epipolar constraints
across multiple rendered views.
Rather than relying on rendered-depth lifting or epipolar
optimization, ObsGS-Loc
constructs query-conditioned 2D-3D correspondences through
reference-ray fitting for pose refinement.

\begin{figure*}[t]
  \centering
  \includegraphics[width=\textwidth]{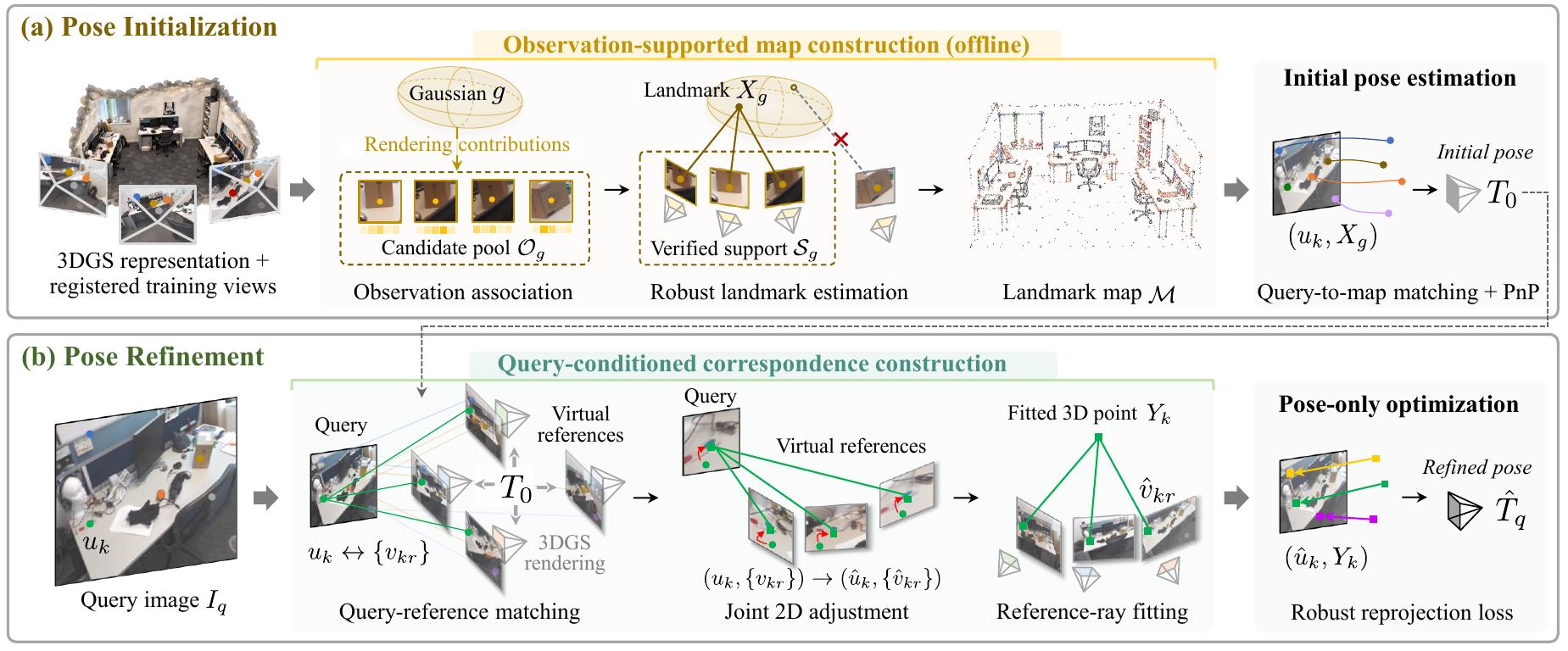}
  \caption{\textbf{Overview of ObsGS-Loc.}
  \textbf{(a) Pose initialization.} Offline, we use Gaussian rendering contributions to group training observations into candidate pools $\mathcal{O}_g$. Robust multi-view estimation yields each landmark position $X_g$ and its verified support $\mathcal{S}_g$. The red cross marks a rejected observation. We aggregate descriptors over $\mathcal{S}_g$ to obtain $d_g$ and store $(d_g,X_g)$ in the persistent map $\mathcal{M}$. At query time, we match features from $I_q$ to $\mathcal{M}$ and estimate $T_0$ with PnP.
  \textbf{(b) Pose refinement.} We match the full query feature set to four virtual references rendered around $T_0$ with the frozen 3DGS model. For each track, we jointly adjust the query and reference keypoints, then fit $Y_k$ using only the reference rays through $\hat{v}_{kr}$. With $\mathcal{C}_q=\{(\hat{u}_k,Y_k)\}_{k\in\mathcal{V}}$ fixed, we minimize a robust reprojection loss to obtain $\hat{T}_q$.}

  \label{fig:overview}
\end{figure*}

\section{Method}
\label{sec:method}

ObsGS-Loc uses a frozen RGB 3DGS model to associate observations and render virtual
views. We estimate 3D coordinates from multi-view feature observations
in both stages of localization (Fig.~\ref{fig:overview}).
For pose initialization (Sec.~\ref{sec:initialization}),
we build a persistent landmark map $\mathcal{M}$ offline, once per scene.
For each query image $I_q$, we match its features to $\mathcal{M}$ and
estimate the initial pose $T_0$ with PnP.
For pose refinement (Sec.~\ref{sec:refinement}),
we construct query-conditioned 2D-3D correspondences from virtual references
rendered around $T_0$ and optimize only the query pose to obtain $\hat{T}_q$.

We represent world-to-camera poses as $T_v=(R_v,t_v)$,
and denote the projection of a world-space point $X$
into view $v$ by $\pi_v(X)=\pi_{K_v}(R_vX+t_v)$,
where $K_v$ is the camera intrinsic matrix of view $v$.

\subsection{Pose Initialization}
\label{sec:initialization}

We construct the persistent landmark map $\mathcal{M}$ from registered training views by pairing each 3D landmark coordinate with a descriptor aggregated from its supporting observations, and reuse $\mathcal{M}$ across queries for initial pose estimation.

\noindent\textbf{Observation association.}
To form candidate multi-view observation pools, we leverage Gaussian rendering
contributions as a scene-aware cue for grouping local features across registered
training views, avoiding explicit pairwise image matching.  We extract
SuperPoint~\cite{detone2018superpoint}
features and represent each observation $i$
as $(v_i,u_i,f_i)$, where $v_i$ denotes
the view index, $u_i\in\mathbb R^2$ is
the keypoint location, and $f_i\in\mathbb R^D$ is its unit-normalized descriptor.
Each observation $i$ is assigned to the Gaussian $g_i\in\mathcal G$ with the largest
rendering contribution at its rasterized
pixel $\bar u_i$, where $\mathcal G$ denotes the set of Gaussians in the scene. The rendering
contribution under $\alpha$-blending and the resulting
assignment are given by
\begin{equation}
\label{eq:rendering_association}
  \begin{aligned}
    a_{ig}
    &= \alpha_{v_i g}(\bar u_i)
    \prod_{h\prec_{v_i}g}
    \bigl(1-\alpha_{v_i h}(\bar u_i)\bigr),\\
    g_i &= \argmax_{g\in\mathcal G} a_{ig},
  \end{aligned}
\end{equation}
where $\alpha_{v_i g}(\bar u_i)$ denotes the 2D
opacity of Gaussian $g$, and $h\prec_{v_i}g$ indicates that
Gaussian $h$ is composited in front of $g$ in view $v_i$.
For each Gaussian $g$, we retain at most one associated
observation per training view, selecting the one with the
largest contribution to form the candidate pool $\mathcal O_g$.

\noindent\textbf{Robust landmark estimation.}
Since $\mathcal O_g$ may contain incorrect associations,
and Gaussian centers may not coincide with the 3D
positions of observed features, we estimate landmark
coordinates using multi-view reprojection errors
and positive-depth constraints.
For a candidate coordinate $X$, its reprojection error and
geometric support are defined as
\begin{equation}
\label{eq:geometric_support}
  \begin{aligned}
    e_i(X)
    &= \|\pi_{v_i}(X)-u_i\|_2,\\
    \mathcal S_g(X)
    &= \{i\in\mathcal O_g \mid
    z_i(X)>0,\; e_i(X)\leq\tau\},
  \end{aligned}
\end{equation}
where $z_i(X)$ is the depth in view $v_i$ and $\tau$ is the
reprojection inlier threshold.
Pairwise and full-pool triangulation of $\mathcal O_g$
generate a set of geometrically feasible hypotheses
$\mathcal H_g^{\mathrm{feas}}$.
We evaluate these Gaussian-associated hypotheses using
a bounded reprojection score~\cite{torr2000mlesac},
which accounts for inlier accuracy while limiting
the influence of inconsistent observations:
\begin{equation}
\label{eq:gcrc_objective}
  \begin{aligned}
    E_g(X)
    &= \sum_{i\in\mathcal O_g}
    \min\left(\frac{e_i(X)^2}{\tau^2},\,1\right),\\
    X_g^0
    &= \argmin_{X\in\mathcal H_g^{\mathrm{feas}}} E_g(X),
  \end{aligned}
\end{equation}
where invalid or behind-camera projections incur
a unit penalty.
Starting from $X_g^0$, we iteratively refine the 3D coordinate by least-squares
fitting over its current support and reevaluate the supporting observations. We accept
updates that improve geometric support or reprojection accuracy without increasing
$E_g$. This yields the refined coordinate $X_g$ and its verified support $\mathcal
S_g$.

We retain geometrically valid landmarks supported by at least
three distinct training views, denoting the corresponding
Gaussians by $\mathcal G_{\mathrm{valid}}$.
For each retained landmark, its descriptor $d_g$ is obtained
by averaging and $\ell_2$-normalizing the descriptors from
the verified support $\mathcal S_g$, which is also used
to estimate $X_g$.
The resulting persistent landmark map is
\(\mathcal M = \{(d_g,X_g)\mid g\in\mathcal G_{\mathrm{valid}}\}\).

\noindent\textbf{Query-to-map pose estimation.}
For each query image $I_q$,
we match its SuperPoint~\cite{detone2018superpoint} features
with the persistent landmark
descriptors in $\mathcal M$ to establish 2D-3D
correspondences. We then estimate
the initial pose $T_0$ using a P3P solver within
LO-RANSAC~\cite{chum2003locally}.
Further details are provided in
Supplementary Sec.~\ref{app:persistent_details}.

\subsection{Pose Refinement}
\label{sec:refinement}

Given the initial pose $T_0$, we exploit nearby
rendered virtual references to construct
query-conditioned 2D-3D correspondences.
These correspondences are then used for robust
pose-only optimization to obtain the refined pose
$\hat T_q$.

\noindent\textbf{Query-reference matching.}
To incorporate query features beyond the initial PnP inliers,
we render four nearby virtual reference
images $\{I_r\}_{r=1}^{4}$ around $T_0$
using the query intrinsics $K_q$.
These references share the orientation of $T_0$,
while their camera centers are symmetrically translated
along the local horizontal and vertical axes.
The translation magnitudes are given by
$b_x=\Delta_{\mathrm{disp}}z_{\mathrm{med}}/f_x$
and $b_y=\Delta_{\mathrm{disp}}z_{\mathrm{med}}/f_y$,
where $f_x$ and $f_y$ denote the query focal lengths and
$\Delta_{\mathrm{disp}}$ denotes the target disparity relative
to the center view at $T_0$. All three quantities are expressed
in geometric pixels, with the longer image side capped at
640 pixels. We render the center view at this resolution and
compute $z_{\mathrm{med}}$ as the $\alpha$-weighted median
of its valid depths. The four virtual references are rendered
at the input query resolution using the corresponding intrinsics.
This configuration provides complementary viewing
baselines and redundant observations for subsequent
3D fitting.
Rendered depth is used to determine the reference
baselines and check rendering validity,
rather than to recover 3D coordinates
from matched features.

For each rendered reference, we match its SuperPoint
features with the complete query feature set using
LightGlue~\cite{lindenberger2023lightglue}.
Matches sharing a query keypoint $u_k$ form a track.
Let $\mathcal{R}_k$ index the matched references and
$v_{kr}$ denote the corresponding keypoint in reference $r$.
We retain tracks with observations in at least two distinct
reference views and non-degenerate ray geometry.

\noindent\textbf{Joint 2D adjustment.}
To mitigate the impact of keypoint localization errors
on short-baseline 3D fitting, we jointly adjust query
and reference keypoint locations within each
multi-reference track using
featuremetric alignment~\cite{lindenberger2021pixsfm}.
We define the feature residual as
$\Delta_{kr}(u,v_r)=F_q(u)-F_r(v_r)$,
where $F_q$ and $F_r$ denote the frozen, normalized
dense feature maps of the query and reference views,
respectively. The adjusted keypoint locations are
obtained by solving
\begin{equation}
\label{eq:featuremetric_adjustment}
  \begin{aligned}
    \min_{u,\{v_r\}}\quad
    &\sum_{r\in\mathcal R_k}
    s_{kr}\rho_f\bigl(\|\Delta_{kr}(u,v_r)\|_2^2\bigr)\\
    &+\lambda_{\mathrm{reg}}P_k(u,\{v_r\}),
  \end{aligned}
\end{equation}
where $s_{kr}$ is the matching score, $\rho_f$ is a Cauchy loss, and $\lambda_{\mathrm{reg}}$ controls the strength of the keypoint displacement regularizer $P_k$.
With match identities fixed, bounded local optimization
yields the adjusted measurements
$(\hat u_k,\{\hat v_{kr}\}_{r\in\mathcal R_k})$.

\noindent\textbf{Reference-ray fitting.}
Using the adjusted reference measurements, we estimate
a query-conditioned 3D point $Y_k$ through reference-ray fitting.
For each reference pose $(R_r,t_r)$, let $C_r=-R_r^\top t_r$ denote its camera center
and $b_{kr}$ the unit world-space ray direction obtained by
back-projecting $\hat v_{kr}$ using $K_q$ and the reference pose. We solve
\begin{equation}
\label{eq:reference_ray_fitting}
Y_k = \argmin_{Y\in\mathbb R^3}
\sum_{r\in\mathcal R_k}
\left\|
(\mathbf I_3-b_{kr}b_{kr}^{\top})
(Y-C_r)
\right\|_2^2.
\end{equation}
The fitted 3D points are paired with the adjusted
query keypoints to form 2D-3D correspondences
$\mathcal C_q=\{(\hat u_k,Y_k)\}_{k\in\mathcal V}$,
where \(\mathcal V\) indexes the retained tracks with fitted 3D points.

\begin{table*}[t]
  \centering
  \captionsetup{font=small,labelfont=normalfont,textfont=normalfont}
  \caption{\textbf{Localization results on 7Scenes.}
  We report median translation and rotation errors (cm/$^\circ$)
  for each scene. Avg.\ denotes the unweighted mean across seven scenes.
  The best and second-best results are \textbf{bold} and
  \underline{underlined}, respectively.}
  \label{tab:main}
  \begingroup
  \normalfont\footnotesize
  \setlength{\tabcolsep}{3pt}
  \renewcommand{\arraystretch}{1.08}
  \begin{tabular*}{\textwidth}{@{}c@{\hspace{3pt}}l@{\extracolsep{\fill}}*{8}{c}@{}}
    \toprule
    & Methods & Chess & Fire & Heads & Office & Pumpkin & RedKitchen & Stairs & Avg.$\downarrow$ \\
    \midrule
    \multirow{3}{*}{\rotatebox[origin=c]{90}{Structure}}
    & AS (SIFT)~\cite{sattler2012active}         & 3/0.87 & 2/1.01 & 1/0.82 & 4/1.15 & 7/1.69 & 5/1.72 & 4/1.01 & 3.71/1.18 \\
    & HLoc (SP+SG)~\cite{sarlin2019coarse}      & 2.39/0.84 & 2.29/0.91 & 1.13/0.77 & 3.14/0.92 & 4.92/1.30 & 4.22/1.39 & 5.05/1.41 & 3.31/1.08 \\
    & DVLAD+R2D2~\cite{torii2015view,revaud2019r2d2}        & 2.56/0.88 & 2.21/0.86 & 0.98/0.75 & 3.48/1.00 & 4.79/1.28 & 4.21/1.44 & 4.60/1.27 & 3.26/1.07 \\
    \midrule
    \multirow{5}{*}{\rotatebox[origin=c]{90}{Regression}}
    & DFNet~\cite{chen2022dfnet}               & 3/1.12 & 6/2.30 & 4/2.29 & 6/1.54 & 7/1.92 & 7/1.74 & 12/2.63 & 6/1.93 \\
    & Marepo~\cite{chen2024marepo}             & 1.9/0.83 & 2.3/0.92 & 2.1/1.24 & 2.9/0.93 & 2.5/0.88 & 2.9/0.98 & 5.9/1.48 & 2.9/1.04 \\
    & DSAC*~\cite{brachmann2021dsacstar}             & 0.50/0.17 & 0.78/0.29 & 0.50/0.34 & 1.19/0.35 & 1.19/0.29 & 0.72/0.21 & 2.65/0.78 & 1.07/0.35 \\
    & ACE~\cite{brachmann2023ace}               & 0.55/0.18 & 0.83/0.33 & 0.53/0.33 & 1.05/0.29 & 1.06/0.22 & 0.77/0.21 & 2.89/0.81 & 1.10/0.34 \\
    & NBE+SLD~\cite{do2022landmarks}           & 0.6/0.18 & 0.7/0.26 & 0.6/0.35 & 1.3/0.33 & 1.5/0.33 & 0.8/0.19 & 2.6/0.72 & 1.16/0.34 \\
    \midrule
    \multirow{11}{*}{\rotatebox[origin=c]{90}{Render}}
    & DFNet+NeFeS$_{50}$~\cite{chen2024nefes}     & 2/0.57 & 2/0.74 & 2/1.28 & 2/0.56 & 2/0.55 & 2/0.57 & 5/1.28 & 2.43/0.79 \\
    & CrossFire~\cite{moreau2023crossfire}         & 1/0.4 & 5/1.9 & 3/2.3 & 5/1.6 & 3/0.8 & 2/0.8 & 12/1.9 & 4.43/1.38 \\
    & PNeRFLoc~\cite{zhao2024pnerfloc}          & 2/0.80 & 2/0.88 & 1/0.83 & 3/1.05 & 6/1.51 & 5/1.54 & 32/5.73 & 7.29/1.76 \\
    & NeRFMatch~\cite{zhou2024nerfmatch}         & 0.95/0.30 & 1.11/0.41 & 1.34/0.92 & 3.09/0.87 & 2.21/0.60 & 1.03/0.28 & 9.26/1.74 & 2.71/0.73 \\
    & ACE+GS-CPR~\cite{liu2025gscpr}        & 0.5/0.15 & 0.6/0.25 & 0.4/0.28 & 0.9/0.26 & 1.0/0.23 & 0.7/0.17 & 1.4/0.42 & 0.78/0.25 \\
    & RAP$_{\mathrm{ref}}$~\cite{li2025rap}    & 0.33/0.11 & 0.51/\underline{0.21} & 0.40/0.29 & \textbf{0.59}/\underline{0.17} & 0.83/0.20 & 0.50/\underline{0.12} & 1.11/0.32 & 0.61/0.20 \\
    & STDLoc~\cite{huang2025stdloc}            & 0.46/0.15 & 0.57/0.24 & 0.45/0.26 & 0.86/0.24 & 0.93/0.21 & 0.63/0.19 & 1.42/0.41 & 0.76/0.24 \\
    & GSplatLoc~\cite{sidorov2025gsplatloc}         & 0.39/0.13 & 0.91/0.29 & 0.94/0.50 & 1.41/0.32 & 1.41/0.26 & 1.32/0.29 & 3.44/0.82 & 1.40/0.37 \\
    & ULF-Loc~\cite{gu2026ulfloc}           & 0.42/0.11 & \underline{0.44}/\textbf{0.19} & \underline{0.36}/0.21 & 0.73/0.20 & 0.92/0.18 & 0.65/0.13 & 1.38/0.36 & 0.70/0.20 \\
    & SplatHLoc~\cite{tao2026splathloc}         & \underline{0.28}/\underline{0.09} & \underline{0.44}/\textbf{0.19} & \textbf{0.29}/\textbf{0.18} & 0.62/0.18 & \underline{0.70}/\underline{0.15} & \underline{0.49}/\underline{0.12} & \underline{1.03}/\underline{0.30} & \underline{0.55}/\underline{0.17} \\
    & \textbf{ObsGS-Loc (Ours)}    & \textbf{0.26}/\textbf{0.08} & \textbf{0.43}/\textbf{0.19} & \textbf{0.29}/\underline{0.20} & \underline{0.61}/\textbf{0.16} & \textbf{0.60}/\textbf{0.14} & \textbf{0.44}/\textbf{0.11} & \textbf{0.89}/\textbf{0.26} & \textbf{0.50}/\textbf{0.16} \\
    \bottomrule
  \end{tabular*}
  \endgroup
\end{table*}

\begin{table}[t]
  \centering
  \captionsetup{font=small,labelfont=normalfont,textfont=normalfont}
  \caption{\textbf{Localization results on 12Scenes.}
  We report median translation and rotation errors (cm/$^\circ$)
  for Apartment 1 and Office 2.
  Avg. denotes the unweighted mean over all available scenes in the full 12Scenes benchmark.
  Complete per-scene results are provided in Supplementary Table~\ref{tab:twelve_comparison}.
  }
  \label{tab:twelve}
  \begingroup
  \normalfont\fontsize{6.3pt}{7.5pt}\selectfont
  \setlength{\tabcolsep}{1pt}
  \renewcommand{\arraystretch}{1.12}
  \begin{tabular*}{\columnwidth}{@{}c@{\hspace{3pt}}l@{\extracolsep{\fill}}*{5}{c}@{}}
    \toprule
    & \multirow{2}{*}{Methods}
    & \multicolumn{2}{c}{Apartment 1}
    & \multicolumn{2}{c}{Office 2}
    & \multirow{2}{*}{Avg.$\downarrow$} \\
    \cmidrule(lr){3-4}\cmidrule(lr){5-6}
    & & kitchen & living & 5a & 5b & \\
    \midrule
    \multirow{6}{*}{\rotatebox[origin=c]{90}{Regression}} & Marepo~\cite{chen2024marepo}  & 1.9/1.2 & 1.7/0.9 & 2.0/0.9 & 2.9/1.1 & 2.1/1.04 \\
     & SCRNet~\cite{li2020hierarchical}  & 2.3/1.3 & 2.4/0.8 & 3.6/1.5 & 3.4/1.2 & 3.0/1.22 \\
     & SCRNet-ID~\cite{ng2021reassessing}  & 2.6/1.4 & 2.0/0.8 & 3.3/1.2 & 3.8/1.3 & 2.8/1.12 \\
     & ACE~\cite{brachmann2023ace}  & 0.53/0.27 & 0.60/0.19 & 0.86/0.33 & 0.82/0.28 & 0.7/0.26 \\
     & GLACE~\cite{wang2024glace}  & 0.49/0.27 & 0.59/0.19 & 0.79/0.31 & 0.80/0.25 & 0.7/0.25 \\
     & NeRF-SCR~\cite{chen2024nerfscr}  & 0.9/0.5 & 2.1/0.6 & 2.5/0.9 & 2.6/0.8 & 2.0/0.76 \\
    \midrule
    \multirow{10}{*}{\rotatebox[origin=c]{90}{Render}} & PNeRFLoc~\cite{zhao2024pnerfloc}  & 1.0/0.6 & 1.5/0.5 & -- & 2.8/0.9 & 2.8/1.08 \\
     & SplatLoc~\cite{zhai2025splatloc}  & 0.8/0.4 & 1.1/0.4 & 1.4/0.6 & 1.5/0.5 & 1.2/0.50 \\
     & GSplatLoc~\cite{sidorov2025gsplatloc}  & 1.31/0.24 & 0.68/0.21 & 3.66/0.37 & 0.94/0.27 & 1.4/0.26 \\
     & GSFFs-PR Feature~\cite{pietrantoni2025gsffs}  & 0.3/0.20 & 0.3/0.18 & 0.9/0.41 & 1.1/0.41 & 0.6/0.27 \\
     & Marepo+GS-CPR~\cite{liu2025gscpr}  & 0.67/0.35 & 0.40/0.19 & 0.69/0.27 & 0.99/0.28 & 0.7/0.28 \\
     & ACE+GS-CPR~\cite{liu2025gscpr}  & 0.46/0.22 & 0.44/0.17 & 0.68/0.27 & 0.57/0.19 & 0.5/0.21 \\
     & STDLoc~\cite{huang2025stdloc}  & \underline{0.26}/\underline{0.17} & 0.36/0.17 & 0.58/0.24 & 0.57/0.22 & \underline{0.4}/0.18 \\
     & ULF-Loc~\cite{gu2026ulfloc}  & 0.29/0.19 & \underline{0.29}/0.14 & 0.47/\underline{0.22} & 0.38/0.16 & \textbf{0.3}/0.15 \\
     & SplatHLoc~\cite{tao2026splathloc}  & 0.29/0.18 & \textbf{0.25}/\underline{0.12} & \underline{0.37}/\textbf{0.16} & \underline{0.36}/\underline{0.14} & \textbf{0.3}/\underline{0.14} \\
     & \textbf{ObsGS-Loc (Ours)}  & \textbf{0.22}/\textbf{0.14} & \textbf{0.25}/\textbf{0.11} & \textbf{0.35}/\textbf{0.16} & \textbf{0.32}/\textbf{0.13} & \textbf{0.3}/\textbf{0.13} \\
    \bottomrule
  \end{tabular*}
  \endgroup
\end{table}

\noindent\textbf{Pose-only optimization.}
With $\mathcal{C}_q$ fixed, we refine only the query
world-to-camera pose $T=(R,t)$.
The reprojection residual is
\mbox{$r_k(T)=\pi_{K_q}(RY_k+t)-\hat{u}_k$}.
Starting from $T_0$, we minimize the robust objective
\begin{equation}
\label{eq:pose_refinement}
  E_{\mathrm{pose}}(T)
  = \frac{1}{|\mathcal V|}
  \sum_{k\in\mathcal V}
  \rho_p\bigl(\|r_k(T)\|_2^2\bigr),
\end{equation}
where $\rho_p$ denotes the Cauchy loss.
The optimized pose is $\hat T_q$; if refinement
fails, we retain $T_0$.
Implementation details are given in
Supplementary Sec.~\ref{app:query_refinement}.

\begin{figure*}[!t]
  \centering
  \includegraphics[width=\textwidth]{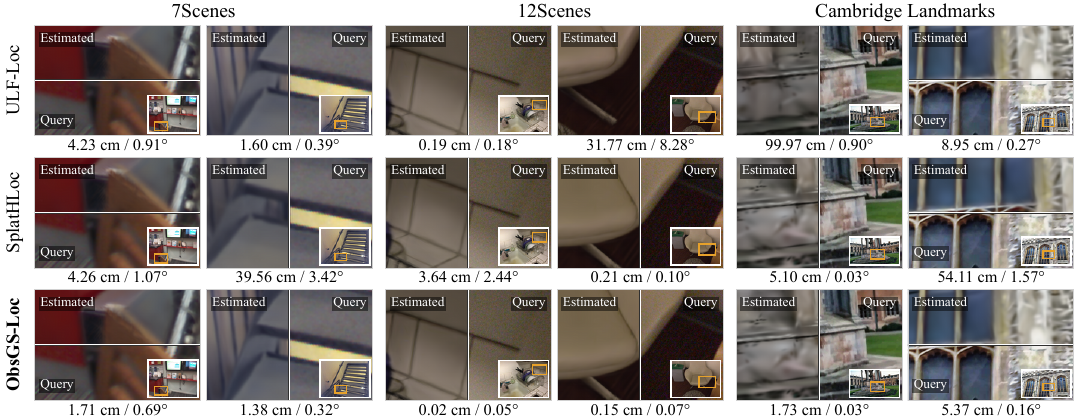}
  \caption{
    \textbf{Qualitative localization comparisons.}
    We compare the query images with views rendered at the final
    estimated poses of ULF-Loc~\cite{gu2026ulfloc}, SplatHLoc~\cite{tao2026splathloc}, and ObsGS-Loc.
    Translation and rotation errors are reported below each image
    in cm and degrees, respectively.
  }
  \label{fig:vis_reloc}
\end{figure*}

\section{Experiments}
\label{sec:experiments}

\subsection{Experimental Setup}
\label{sec:setup}

\noindent\textbf{Datasets.}
We evaluate our method on three public localization benchmarks: the indoor 7Scenes~\cite{shotton2013scene} and 12Scenes~\cite{valentin2016learning}, and the outdoor Cambridge Landmarks~\cite{kendall2015posenet}. Following the protocols in ~\cite{gu2026ulfloc,tao2026splathloc,lee2026splitgsloc}, we use the SfM-derived reference poses~\cite{brachmann2021limits} for 7Scenes and 12Scenes.

\noindent\textbf{Evaluation metrics.}
To evaluate pose accuracy, we report per-scene median translation and
rotation errors (cm/$^\circ$), as well as localization recall, defined
as the percentage of query images localized within specified translation
and rotation error thresholds.
For our method, dataset-level averages are unweighted means across all scenes. For baselines with missing results, averages cover the reported scenes.

\noindent\textbf{Baselines.}
We compare ObsGS-Loc with structure-based (\eg, AS~\cite{sattler2012active}, HLoc~\cite{sarlin2019coarse}), regression-based (\eg, Marepo~\cite{chen2024marepo}, ACE~\cite{brachmann2023ace}), and NeRF/3DGS-based (\eg, NeRFMatch~\cite{zhou2024nerfmatch}, STDLoc~\cite{huang2025stdloc}, ULF-Loc~\cite{gu2026ulfloc}) methods, grouped as \emph{Structure}, \emph{Regression}, and \emph{Render} in the comparison tables, respectively.

\noindent\textbf{Implementation details.}
For each scene, we train a standard RGB 3DGS
model~\cite{kerbl2023gaussians} for 30,000 iterations
using registered training views, and keep it frozen
during landmark construction and localization.
We extract SuperPoint~\cite{detone2018superpoint}
features, use LightGlue~\cite{lindenberger2023lightglue}
for image-pair matching, and employ frozen
ImageNet-pretrained VGG16~\cite{simonyan2015very}
features for joint 2D adjustment.
Keypoints extracted from input RGB images are mapped
to geometric coordinates with the longest image side
capped at 640 px.
We use a reprojection threshold of $\tau=2$ px
for persistent landmark support verification and
a target disparity of $\Delta_{\mathrm{disp}}=16$ px
for virtual reference placement.
Our experiments are conducted on an NVIDIA RTX 4090 GPU.

\subsection{Localization Accuracy}
\label{sec:comparison}

\begin{table}[t]
  \centering
  \captionsetup{font=small,labelfont=normalfont,textfont=normalfont}
  \caption{\textbf{Localization results on Cambridge Landmarks.}
  We report median translation and rotation errors (cm/$^\circ$).
  Avg. denotes the unweighted mean over available scenes.
  Dashes indicate unreported results.}
  \label{tab:cambridge}
  \begingroup
  \normalfont\footnotesize
  \setlength{\tabcolsep}{1.5pt}
  \renewcommand{\arraystretch}{1.12}
  \resizebox{\columnwidth}{!}{%
  \begin{tabular}{@{}c@{\hspace{3pt}}l*{6}{c}@{}}
    \toprule
    & Methods & Court & College & Hospital & Shop & Church & Avg.$\downarrow$ \\
    \midrule
    \multirow{3}{*}{\rotatebox[origin=c]{90}{Structure}} & AS (SIFT)~\cite{sattler2017efficient} & 24/0.13 & 13/0.22 & 20/0.36 & 4/0.21 & 8/0.25 & 14/0.23 \\
     & HLoc (SP+SG)~\cite{sarlin2019coarse} & 17.7/0.11 & \textbf{11.0}/0.20 & 15.1/0.31 & 4.2/0.20 & 7.0/0.22 & 11.0/0.21 \\
     & PixLoc~\cite{sarlin2021pixloc} & 30/0.1 & 14/0.2 & 16/0.3 & 5/0.2 & 10/0.3 & 15/0.2 \\
    \midrule
    \multirow{7}{*}{\rotatebox[origin=c]{90}{Regression}} & DFNet~\cite{chen2022dfnet} & -- & 73/2.37 & 200/2.98 & 67/2.21 & 137/4.02 & 119/2.90 \\
     & LENS~\cite{moreau2022lens} & -- & 33/0.5 & 44/0.9 & 27/1.6 & 53/1.6 & 39/1.2 \\
     & PMNet~\cite{lin2024pmnet} & -- & 31/0.55 & 44/0.79 & 17/0.86 & 31/0.96 & 31/0.79 \\
     & DSAC*~\cite{brachmann2021dsacstar} & 33.0/0.21 & 17.9/0.31 & 21.1/0.40 & 5.2/0.24 & 15.4/0.51 & 18.5/0.33 \\
     & ACE (Poker)~\cite{brachmann2023ace} & 28/0.1 & 18/0.3 & 25/0.5 & 5/0.3 & 9/0.3 & 17/0.3 \\
     & NeuMap~\cite{tang2023neumap} & \textbf{6}/0.10 & 14/0.19 & 19/0.36 & 6/0.25 & 17/0.53 & 12/0.29 \\
     & GLACE~\cite{wang2024glace} & 19/0.1 & 19/0.3 & 17/0.4 & 4/0.2 & 9/0.3 & 14/0.3 \\
    \midrule
    \multirow{12}{*}{\rotatebox[origin=c]{90}{Render}} & CrossFire~\cite{moreau2023crossfire} & -- & 47/0.7 & 43/0.7 & 20/1.2 & 39/1.4 & 37/1.0 \\
     & DFNet+NeFeS$_{50}$~\cite{chen2024nefes} & -- & 37/0.54 & 52/0.88 & 15/0.53 & 37/1.14 & 35/0.77 \\
     & HR-APR~\cite{liu2024hrapr} & -- & 36/0.58 & 53/0.89 & 13/0.51 & 38/1.16 & 35/0.78 \\
     & NeRFMatch~\cite{zhou2024nerfmatch} & 19.6/0.09 & \underline{12.5}/0.23 & 20.9/0.38 & 8.4/0.40 & 10.9/0.35 & 14.5/0.29 \\
     & MCLoc~\cite{trivigno2024mcloc} & -- & 31/0.42 & 39/0.73 & 12/0.45 & 26/0.88 & 27/0.62 \\
     & GSplatLoc~\cite{sidorov2025gsplatloc} & -- & 31/0.49 & 16/0.68 & 4/0.34 & 14/0.42 & 16/0.48 \\
     & GSFFs-PR Feature~\cite{pietrantoni2025gsffs} & -- & 17/0.26 & 18/0.36 & 4/0.25 & 8/0.26 & 12/0.28 \\
     & STDLoc~\cite{huang2025stdloc} & 15.7/\underline{0.06} & 15.0/\underline{0.17} & 11.9/0.21 & 3.0/0.13 & 4.7/0.14 & 10.1/0.14 \\
     & ACE+GS-CPR~\cite{liu2025gscpr} & -- & 20/0.29 & 21/0.40 & 5/0.24 & 13/0.40 & 15/0.33 \\
     & ULF-Loc~\cite{gu2026ulfloc} & \underline{7.49}/\textbf{0.04} & 17.03/0.19 & 10.26/\underline{0.19} & \underline{2.83}/0.14 & \underline{3.65}/\underline{0.11} & \underline{8.3}/\underline{0.13} \\
     & SplatHLoc~\cite{tao2026splathloc} & 14/0.07 & 17/0.21 & \textbf{8}/\textbf{0.15} & 3/\underline{0.12} & 4/0.12 & 9/\underline{0.13} \\
     & \textbf{ObsGS-Loc (Ours)} &7.50/\textbf{0.04}& 12.73/\textbf{0.12} & \underline{9.51}/\underline{0.19} & \textbf{1.94}/\textbf{0.10} & \textbf{2.65}/\textbf{0.09} & \textbf{6.9}/\textbf{0.11} \\
    \bottomrule
  \end{tabular}}
  \endgroup
\end{table}

\begin{table}[t]
  \centering
  \captionsetup{font=small,labelfont=normalfont,textfont=normalfont}
  \caption{\textbf{Localization recall on 7Scenes, 12Scenes, and Cambridge Landmarks.}
  $[a/b]$ denotes thresholds of $a$ cm for translation
  and $b^\circ$ for rotation.
  Dashes indicate unreported results.
  }
  \label{tab:recall}
  \begingroup
  \normalfont\fontsize{7.5pt}{9pt}\selectfont
  \setlength{\tabcolsep}{1.5pt}
  \renewcommand{\arraystretch}{1.12}
  \begin{tabular*}{\columnwidth}{@{\extracolsep{\fill}}l*{8}{c}@{}}
    \toprule
    \multirow{2}{*}{Methods}
      & \multicolumn{3}{c}{7Scenes}
      & \multicolumn{3}{c}{12Scenes}
      & \multicolumn{2}{c}{Cambridge} \\
    \cmidrule(lr){2-4}\cmidrule(lr){5-7}\cmidrule(l){8-9}
      & [5/5] & [2/2] & [1/1] & [5/5] & [2/2] & [1/1] & [50/5] & [15/5] \\
    \midrule
    HLoc (SP+SG)~\cite{sarlin2019coarse} & 95.7 & 84.5 & -- & -- & -- & -- & -- & -- \\
    DVLAD+R2D2~\cite{torii2015view,revaud2019r2d2} & 95.7 & 87.2 & -- & -- & -- & -- & -- & -- \\
    Marepo~\cite{chen2024marepo} & 84.0 & 33.7 & 6.2 & 95.0 & 50.4 & 9.9 & -- & -- \\
    DSAC*~\cite{brachmann2021dsacstar} & 97.8 & 80.7 & -- & \underline{99.8} & 96.7 & -- & -- & -- \\
    ACE~\cite{brachmann2023ace} & 97.1 & 83.3 & 56.3 & \textbf{100} & 97.2 & 75.0 & 78.7 & 43.1 \\
    GLACE~\cite{wang2024glace} & 95.6 & 82.2 & 57.1 & \textbf{100} & 97.5 & 78.6 & 91.0 & 62.8 \\
    GSplatLoc~\cite{sidorov2025gsplatloc} & 78.0 & -- & 34.6 & 91.9 & 70.3 & 45.4 & -- & -- \\
    STDLoc~\cite{huang2025stdloc} & 99.1 & 90.9 & 72.8 & 98.4 & 97.2 & 90.1 & \underline{95.4} & 70.8 \\
    Marepo+GS-CPR~\cite{liu2025gscpr} & 99.4 & 89.6 & 59.8 & 98.9 & 90.9 & 72.7 & -- & -- \\
    ACE+GS-CPR~\cite{liu2025gscpr} & \textbf{99.9} & 92.9 & 66 & \textbf{100} & 98.7 & 87.1 & 84.6 & 56.8 \\
    ULF-Loc~\cite{gu2026ulfloc} & 99.5 & 93.2 & 75.0 & 99.2 & \underline{98.8} & \underline{94.1} & 93.7 & \underline{72.0} \\
    SplatHLoc~\cite{tao2026splathloc} & 98.4 & \underline{93.8} & \underline{79.4} & 99.0  & 97.3 & 92.2 & 88.7 & 67.8 \\
    \textbf{ObsGS-Loc (Ours)} & \underline{99.7} & \textbf{96.7} & \textbf{84.2} & \underline{99.8} & \textbf{99.6} & \textbf{96.9} & \textbf{96.2} & \textbf{79.2}\\
    \bottomrule
  \end{tabular*}
  \endgroup
\end{table}

\noindent\textbf{Localization errors.}
On the indoor 7Scenes dataset (Table~\ref{tab:main}), ObsGS-Loc achieves
the lowest average median translation and rotation errors of
0.50\,cm/0.16$^\circ$. Notably, on the challenging Stairs scene,
it attains a median translation error of 0.89\,cm, outperforming
SplatHLoc~\cite{tao2026splathloc} (1.03\,cm) and
ULF-Loc~\cite{gu2026ulfloc} (1.38\,cm).
On 12Scenes (Table~\ref{tab:twelve}), ObsGS-Loc matches or improves
upon the best baseline on both translation and rotation error across all
four reported scenes.
On the outdoor Cambridge Landmarks dataset (Table~\ref{tab:cambridge}),
ObsGS-Loc also yields the lowest average median errors of
6.9\,cm/0.11$^\circ$, reducing the average translation error by
16.9\% and 23.3\% relative to ULF-Loc and SplatHLoc, respectively.
These results demonstrate
its effectiveness across indoor and outdoor environments.
Fig.~\ref{fig:vis_reloc} presents
qualitative comparisons using views rendered at
the final estimated poses under the same 3DGS model.
ObsGS-Loc demonstrates
better visual alignment with the query images in challenging cases.

\noindent\textbf{Localization recall.}
As shown in Table~\ref{tab:recall}, ObsGS-Loc achieves
comparable or even superior localization recall across
evaluation thresholds. On 7Scenes, its scene-averaged recall
advantage over SplatHLoc increases from 1.3 percentage points
at 5\,cm/5$^\circ$ to 4.8 percentage points at 1\,cm/1$^\circ$,
indicating a widening performance gap under stricter
localization thresholds. On Cambridge Landmarks, ObsGS-Loc also
outperforms ULF-Loc by 7.2 percentage points at 15\,cm/5$^\circ$.
Full per-scene results are reported in
Supplementary Sec.~\ref{app:localization_results}.

\subsection{Analysis of Pose Initialization}
\label{sec:analysis_landmark}

\begin{figure}[t]
  \centering
  \captionsetup[subfigure]{
    justification=centering,
    singlelinecheck=false
  }

  \begin{subfigure}{\linewidth}
    \centering
    \includegraphics[width=\linewidth]{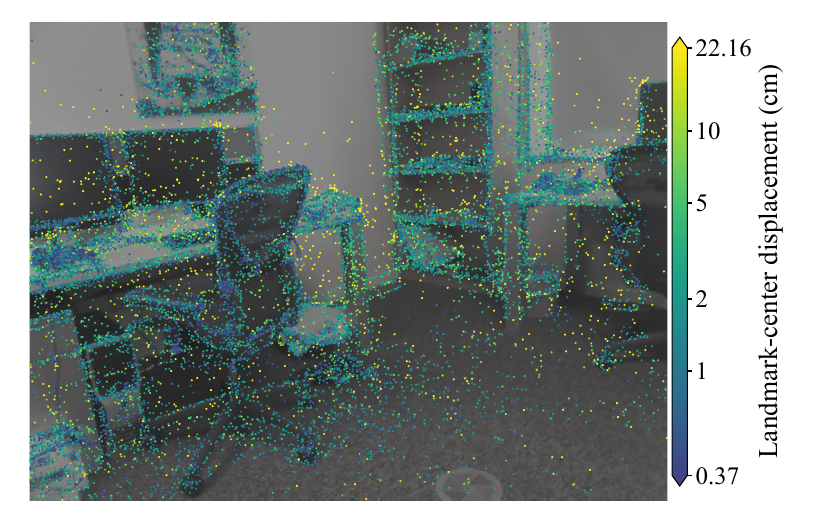}
    \caption{Spatial distribution of persistent landmarks}
    \label{fig:landmark_distribution}
  \end{subfigure}

  \vspace{1mm}

  \begin{subfigure}{\linewidth}
    \centering
    \includegraphics[width=\linewidth]{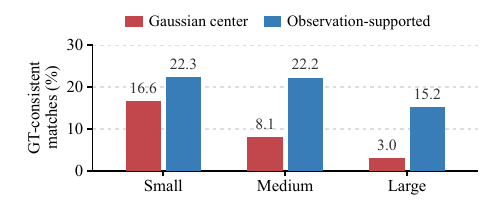}
    \caption{Geometric consistency across displacement groups}
    \label{fig:displacement_consistency}
  \end{subfigure}

  \caption{
    \textbf{Spatial distribution and geometric consistency
    of observation-supported landmarks.}
    (a) Landmarks in an Office view from 7Scenes, colored
    by displacement from Gaussian centers.
    (b) GT-based geometric consistency (2 px) of fixed
    query-to-map matches across displacement
    tertiles, averaged over 7Scenes.
  }
  \label{fig:landmark_analysis}
\end{figure}

\noindent\textbf{Landmark geometry.}
Fig.~\ref{fig:landmark_analysis}(a) visualizes the
displacement between observation-supported
landmarks and their associated Gaussian centers.
To assess the geometric relevance of these differences,
Fig.~\ref{fig:landmark_analysis}(b) shows that
observation-supported coordinates improve geometric
consistency across all displacement groups.
From Small to Medium, their consistency remains nearly
unchanged (22.3\% vs.\ 22.2\%), while Gaussian-center
consistency drops from 16.6\% to 8.1\%.
These results indicate that multi-view coordinate estimation
improves correspondence geometry without changing
feature-match identities.

\begin{table}[t]
  \centering
  \captionsetup{font=small,labelfont=normalfont,textfont=normalfont}
  \caption{\textbf{Persistent landmark construction variants on 7Scenes.}
  All configurations are evaluated at pose initialization
  without refinement. R@1 and R@2 denote recall (\%)
  at 1\,cm/1$^\circ$ and 2\,cm/2$^\circ$, respectively.}
  \label{tab:persistent_ablation}
  \begingroup
  \normalfont\footnotesize
  \setlength{\tabcolsep}{4pt}
  \renewcommand{\arraystretch}{1.12}
  \begin{tabular*}{\columnwidth}{@{\extracolsep{\fill}}lcccc@{}}
    \toprule
    Landmark construction & cm$\downarrow$ & $^\circ\downarrow$
      & R@1$\uparrow$ & R@2$\uparrow$ \\
    \midrule
    Feature-track grouping & 0.79 & 0.24 & 67.7 & 90.1  \\
    Gaussian-center coordinates & 1.14 & 0.35 & 48.9 & 79.2 \\
    Full-pool landmark estimation & 0.70 & 0.22 & 70.8 & 90.5 \\
    ObsGS-Loc (initial pose) & \textbf{0.67} & \textbf{0.21}
      & \textbf{72.6} & \textbf{92.1} \\
    \bottomrule
  \end{tabular*}
  \endgroup
\end{table}

\noindent\textbf{Landmark construction.}
Table~\ref{tab:persistent_ablation} compares persistent
landmark construction variants for pose initialization.
With the same robust landmark estimator and pose
initialization procedure, Gaussian association achieves
72.6\% R@1, compared with 67.7\% for feature-track grouping.
Replacing observation-supported coordinates with Gaussian
centers reduces R@1 from 72.6\% to 48.9\%, with landmark
identities, descriptors, and query matches held fixed.
Full-pool landmark estimation uses all Gaussian-associated
candidate observations for coordinate fitting and
descriptor aggregation, yielding 70.8\% R@1.
These results support Gaussian-based observation grouping
and the use of verified observations for landmark
construction (see Supplementary Sec.~\ref{app:landmark_analysis}).

\subsection{Analysis of Pose Refinement}
\label{sec:analysis_refinement}

\begin{figure}[t]
  \centering
  \includegraphics[width=\linewidth]{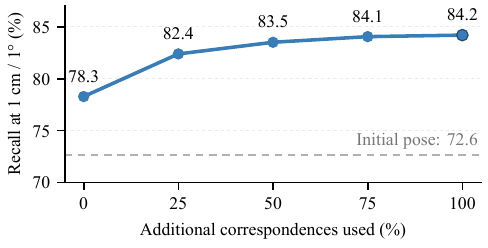}
  \caption{\textbf{Effect of additional correspondences on refinement.}
  Scene-averaged R@1 on 7Scenes with increasing fractions of additional query-conditioned correspondences.
  At 0\%, refinement uses only reconstructed tracks whose query keypoints were initial PnP inliers.
  At 100\%, it uses all retained tracks.
  The dashed line indicates recall before refinement.}

  \label{fig:additional_correspondences}
\end{figure}

 \suppressfloats[t]
\begin{table}[t]
  \centering
  \captionsetup{font=small,labelfont=normalfont,textfont=normalfont}
  \caption{\textbf{Query-conditioned refinement variants on 7Scenes.}
  All configurations use the same persistent map and initial poses. }
  \label{tab:refinement_ablation}
  \begingroup
  \normalfont\footnotesize
  \setlength{\tabcolsep}{4pt}
  \renewcommand{\arraystretch}{1.12}
  \begin{tabular*}{\columnwidth}{@{\extracolsep{\fill}}lcccc@{}}
    \toprule
    Refinement configuration & cm$\downarrow$ & $^\circ\downarrow$
      & R@1$\uparrow$ & R@2$\uparrow$ \\
    \midrule
    Initial-inlier tracks only & 0.57 & 0.18 & 78.3 & 94.7 \\
    Rendered-depth lifting & 0.57 & 0.18 & 79.5 & 95.0 \\
    w/o joint 2D adjustment & 0.54 & 0.17 & 82.4 & 96.5  \\
    ObsGS-Loc (refined pose) & \textbf{0.50} & \textbf{0.16} & \textbf{84.2} & \textbf{96.7} \\
    \bottomrule
  \end{tabular*}
  \endgroup
\end{table}

\noindent\textbf{Query-conditioned correspondences.}
To assess the contribution of additional correspondences,
we progressively expand the query-conditioned correspondence
set while keeping the initial poses, constructed
2D-3D measurements, and pose solver fixed.
As shown in Fig.~\ref{fig:additional_correspondences},
even with no additional tracks (0\%), refining the pose with
reconstructed correspondences for the initial PnP inlier keypoints
already raises R@1 from 72.6\% to 78.3\%.
R@1 further increases to 82.4\% with 25\% of the additional
correspondences and to 84.2\% with the full set.
On 7Scenes, the full set contains an average of 354 additional
correspondences per query, of which 188 are geometrically
consistent within 2 px under GT poses.
These results show that refinement with initial-inlier tracks
alone improves localization, while additional correspondences
yield further gains with diminishing returns.

\noindent\textbf{Refinement ablations.}
Table~\ref{tab:refinement_ablation} examines the effects
of 3D coordinate estimation and joint 2D adjustment
on pose refinement.
Compared with the initial pose $T_0$, the full pipeline
improves R@1 from 72.6\% to 84.2\%, and reduces
scene-averaged median translation and rotation errors
from 0.67\,cm/0.21$^\circ$ to 0.50\,cm/0.16$^\circ$.
For the depth-lifting variant, we backproject adjusted
reference keypoints using rendered depth and average
the resulting world-space 3D points across references.
With the same matches, adjusted 2D measurements,
and pose optimizer, this variant achieves 79.5\% R@1,
compared with 84.2\% for reference-ray fitting.
Removing joint 2D adjustment reduces R@1 to 82.4\%,
indicating a modest but measurable benefit from
refining query and reference keypoint measurements.
Ablation protocols are detailed in
Supplementary Sec.~\ref{app:refinement_ablations}.

\noindent\textbf{Target disparity sensitivity.}
Varying $\Delta_{\mathrm{disp}}$ (8--24 geometric pixels, default 16)
scales both the virtual-reference baselines and the translation bound.
With all other settings fixed, results remain stable on 7Scenes and
Cambridge Landmarks (Supplementary Table~F and Sec.~C.2).

\subsection{Map Capacity and System Efficiency}
\label{sec:capacity}

\begin{figure}[!t]
  \centering
  \includegraphics[width=\linewidth]{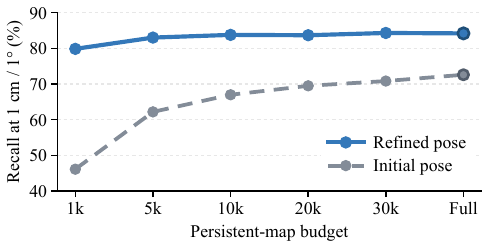}
  \caption{\textbf{Effect of persistent-map capacity on localization.}
  Scene-averaged R@1 of ObsGS-Loc on 7Scenes
  before and after query-conditioned refinement,
  using nested landmark subsets. Fixed budgets
  retain 1k--30k landmarks per scene, while Full
  retains all valid landmarks (68.7k per scene on
  average).}
  \label{fig:map_capacity}
\end{figure}

\begin{table}[t]
  \centering
  \captionsetup{font=small,labelfont=normalfont,textfont=normalfont}
  \caption{\textbf{Map capacity and localization accuracy on 7Scenes.}
  Landmark counts denote scene-averaged descriptor-coordinate entries. Existing methods retain their native localization settings.
  Dashes indicate unreported results.}
  \label{tab:comparison_map}
  \begingroup
  \setlength{\tabcolsep}{3.8pt}
  \footnotesize
  \resizebox{\columnwidth}{!}{%
  \begin{tabular}{lccccc}
    \toprule
    \multirow{2}{*}{Methods} & \multirow{2}{*}{\shortstack{Landmarks\\(Avg.)}} & \multicolumn{2}{c}{Initial pose} & \multicolumn{2}{c}{Refined pose} \\
    \cmidrule(lr){3-4} \cmidrule(lr){5-6}
     & & cm\,/\,$^\circ\downarrow$ & R@1$\uparrow$ & cm\,/\,$^\circ\downarrow$ & R@1$\uparrow$ \\
    \midrule
    ULF-Loc~\cite{gu2026ulfloc} & 20.0k & 1.11\,/\,0.29 & 49.9 & 0.70\,/\,0.20 & 75.0 \\
    SplitGS-Loc~\cite{lee2026splitgsloc} & 89.4k & 1.03\,/\,0.26 & 53.0 & -- & -- \\
    \midrule
    ObsGS-Loc (1k) & 1.0k & 1.33\,/\,0.37 & 46.1 & 0.56\,/\,0.17 & 79.9 \\
    ObsGS-Loc (20k) & 20.0k & 0.74\,/\,0.22 & 69.5 & 0.51\,/\,0.16 & 83.7 \\
    ObsGS-Loc (Full) & 68.7k & 0.67\,/\,0.21 & 72.6 & 0.50\,/\,0.16 & 84.2 \\
    \bottomrule
  \end{tabular}%
  }
  \endgroup
\end{table}

\noindent\textbf{Persistent-map capacity.}
We evaluate nested persistent-map budgets using a
fixed coverage-based ranking
(see Supplementary Sec.~\ref{app:map_capacity}).
As shown in Fig.~\ref{fig:map_capacity}, reducing the map
from Full to 1k landmarks decreases initialization R@1
from 72.6\% to 46.1\%, whereas refined R@1 drops only
from 84.2\% to 79.9\%.
 This 33.8-point gain at 1k demonstrates that
 query-conditioned refinement reduces sensitivity to persistent-map capacity.

\noindent\textbf{Comparison with existing methods.}
Table~\ref{tab:comparison_map} compares localization accuracy and persistent-map capacity across different methods.
With 20k landmarks per scene, ObsGS-Loc achieves 69.5\% initialization R@1 and 83.7\% after refinement, compared with 49.9\% and 75.0\% for ULF-Loc~\cite{gu2026ulfloc}.
Even with only 1k landmarks, ObsGS-Loc achieves 79.9\% refined R@1.
SplitGS-Loc~\cite{lee2026splitgsloc} uses 89.4k landmark entries on average and achieves 53.0\% initialization R@1, whereas ObsGS-Loc reaches 72.6\% with 68.7k entries.
These results demonstrate favorable localization accuracy across different persistent-map capacities.

\noindent\textbf{Runtime and map storage.}
On 7Scenes, persistent landmark construction
takes 348.1\,s ($\sim$5.8\,min) per scene on average,
including 171.4\,s for robust landmark estimation
but excluding RGB 3DGS training.
The persistent descriptor-coordinate map occupies 71.7 MB per scene on average, decreasing to 20.9 MB and 1.0 MB at 20k and 1k entries, respectively.
These storage figures exclude the 3DGS model.
Per-query pose initialization and query-conditioned refinement
take 99.5 ms and 245.6 ms, respectively, totaling 345.1 ms on an RTX 4090 GPU
(see Supplementary Sec.~\ref{app:runtime}).

\section{Conclusion}
\label{sec:conclusion}

We presented ObsGS-Loc, a framework that decouples the rendering representation from localization geometry to address the coordinate-observation mismatch of Gaussian-center landmarks.
Using a frozen RGB 3DGS model for observation association and virtual-reference rendering, ObsGS-Loc estimates persistent landmarks from verified training observations for initialization and fits query-conditioned 3D points from reference rays for refinement.
Experiments on 7Scenes, 12Scenes, and Cambridge Landmarks demonstrate state-of-the-art localization accuracy.
On 7Scenes, refinement also reduces sensitivity to persistent-map capacity.
ObsGS-Loc thus enables accurate visual localization using existing RGB 3DGS models without retraining.

{
  \small
  \bibliographystyle{ieeenat_fullname}
  \bibliography{main}
}

\backrefsetup{disable}
\clearpage
\renewcommand{\thepage}{\arabic{page}}
\maketitlesupplementary
\appendix
\ifdefined\linenumbers
  \edef\suppLineOffset{\number\value{linenumber}}
  \renewcommand*{\thelinenumber}{%
    \fillzeros[3]{\number\numexpr\value{linenumber}-\suppLineOffset\relax}}
\fi
\setcounter{dbltopnumber}{4}
\setcounter{equation}{0}
\renewcommand{\theequation}{S\arabic{equation}}
\renewcommand{\theHequation}{supp.\arabic{equation}}
\setcounter{table}{0}
\renewcommand{\thetable}{\Alph{table}}
\renewcommand{\theHtable}{supp.\Alph{table}}
\setcounter{figure}{0}
\renewcommand{\thefigure}{\Alph{figure}}
\renewcommand{\theHfigure}{supp.\Alph{figure}}
\setcounter{algorithm}{0}
\renewcommand{\thealgorithm}{S\arabic{algorithm}}
\captionsetup[algorithm]{labelsep=colon}
\providecommand{\theHalgorithm}{}
\renewcommand{\theHalgorithm}{supp.\arabic{algorithm}}

\section*{Contents}
\vspace{-4pt}
\noindent
\begin{tabular}{@{}l@{\hspace{0.8em}}l@{}}
  \textbf{A} & \hyperref[app:implementation]{Method and Evaluation Details} \\
  \textbf{B} & \hyperref[app:localization_results]{Additional Localization Results} \\
  \textbf{C} & \hyperref[app:analysis]{Additional Analysis Details} \\
  \textbf{D} & \hyperref[app:runtime]{Runtime and Efficiency} \\
  \textbf{E} & \hyperref[app:spatial_error]{Spatial Error Visualization} \\
\end{tabular}\par
\vspace{4pt}

\section{Method and Evaluation Details}
\label{app:implementation}

\subsection{Coordinate-Observation Mismatch Analysis}
\label{app:cross_scene_reprojection_consistency}
To quantify the coordinate-observation mismatch in
Fig.~\ref{fig:abstract_scene}, we compare rendering-associated
Gaussian centers against independently fitted feature-track
references on the same held-out mapping views.

\noindent\textbf{Independent track references.}
Within each mapping sequence, we sample every tenth frame and hold
out every third sampled frame for evaluation. On the remaining
fitting frames, we extract up to 2,048 SuperPoint features per view,
match pairs at sequence offsets of 1, 2, and 4 with LightGlue, and
retain fitting-view matches with square-root Sampson error at most
2 native pixels to build multi-view tracks (at most one observation
per view). For each track, we linearly triangulate
its 3D coordinate and refine it with fixed cameras using a soft-$L_1$
reprojection loss with a 1-pixel scale. We retain well-conditioned
tracks with at least three positive-depth fitting views,
median/maximum fitting errors within 1.5/4 pixels, and a maximum
viewing-ray angle of at least 2$^\circ$. Each held-out view is
matched to its four nearest fitting views, and a held-out observation
is attached to a track when at least two of these views agree
unambiguously. We evaluate tracks with at least two held-out
observations and keep their fitted 3D coordinates fixed prior to
Gaussian association.

\noindent\textbf{Association and evaluation.}
For each fitting observation $i$ of track $t$, let $a_{tig}$ denote
Gaussian $g$'s rendering contribution as defined in Eq.~\eqref{eq:rendering_association}.
We normalize contributions per observation and assign track $t$ to
the Gaussian with the largest accumulated weight across its fitting
views $\mathcal{F}_t$:
\begin{equation}
\begin{aligned}
\tilde{a}_{tig} &= a_{tig}/\textstyle\sum_{h\in\mathcal{G}} a_{tih},\\
g_t &= \argmax_{g\in\mathcal{G}}\textstyle\sum_{i\in\mathcal{F}_t}\tilde{a}_{tig}.
\end{aligned}
\label{eq:app_render_association}
\end{equation}
Observations with zero total contribution are assigned zero weight,
and tracks without positive accumulated weight remain unassociated.
For each coordinate definition (track reference or Gaussian center),
we compute each track's median reprojection error over its held-out
observations in native image pixels (640$\times$480 on 7Scenes;
1920$\times$1080 on Cambridge Landmarks) and report the scene-level
median across all eligible tracks. Unassociated tracks receive
infinite Gaussian-center error, and any invalid (\eg, behind-camera)
held-out projection sets that track's error to infinity for the
corresponding coordinate definition. For Gaussian centers, both cases
are counted as failures (GC fail.), while all eligible tracks remain
in the evaluation.
As summarized in Table~\ref{tab:center_track_reprojection} (78,448
eligible tracks in total, including 838 failures), Gaussian centers
yield median reprojection errors 2.5 to 4.4 times those of track
references across all twelve scenes.
\begin{table}[t]
  \centering
  \captionsetup{font=small,labelfont=normalfont,textfont=normalfont}
  \caption{\textbf{Held-out reprojection consistency.}
  Track counts report eligible (Total), Gaussian-associated (Assoc.),
  and failed Gaussian-center tracks (GC fail.).
  Errors are scene-level medians in native image pixels.
  Summary rows give summed counts and unweighted averages across scenes.}
    \label{tab:center_track_reprojection}
  \begingroup
  \normalfont\footnotesize
  \setlength{\tabcolsep}{2pt}
  \renewcommand{\arraystretch}{1.08}
  \begin{tabular*}{\columnwidth}{@{\extracolsep{\fill}}lrrrcc@{}}
    \toprule
    \multirow{2}{*}{Scene}
      & \multicolumn{3}{c}{Track counts}
      & \multicolumn{2}{c}{Median error (px)$\downarrow$} \\
    \cmidrule(lr){2-4}\cmidrule(lr){5-6}
      & Total & Assoc. & GC fail.
      & Gaussian
      & Track ref. \\
    \midrule
    \multicolumn{6}{@{}l}{\emph{7Scenes (640$\times$480)}} \\
    Chess      & 11,129 & 11,129 & 46  & 4.576 & 1.410 \\
    Fire       & 4,612  & 4,612  & 16  & 3.660 & 1.462 \\
    Heads      & 2,087  & 2,087  & 53  & 4.879 & 1.702 \\
    Office     & 16,109 & 16,109 & 226 & 5.777 & 1.499 \\
    Pumpkin    & 10,509 & 10,509 & 0   & 4.407 & 1.377 \\
    RedKitchen & 25,553 & 25,553 & 23  & 5.159 & 1.426 \\
    Stairs     & 2,931  & 2,931  & 454 & 6.283 & 1.414 \\
    \cmidrule{1-6}
    Total / Avg. & 72,930 & 72,930 & 818 & 4.963 & 1.470 \\
    \midrule
    \multicolumn{6}{@{}l}{\emph{Cambridge Landmarks (1920$\times$1080)}} \\
    GreatCourt    & 1,759 & 1,755 & 10 & 6.869 & 1.819 \\
    KingsCollege  & 2,756 & 2,751 & 9  & 5.518 & 1.749 \\
    OldHospital   & 228   & 228   & 0  & 6.489 & 2.504 \\
    ShopFacade    & 38    & 38    & 0  & 7.300 & 1.999 \\
    StMarysChurch & 737   & 736   & 1  & 8.616 & 2.143 \\
    \cmidrule{1-6}
    Total / Avg. & 5,518 & 5,508 & 20 & 6.958 & 2.043 \\
    \bottomrule
  \end{tabular*}
  \endgroup
\end{table}

\subsection{Pose Initialization Details}
\label{app:persistent_details}

\noindent\textbf{Measurement conventions and association.}
For landmark construction and localization, geometric residuals are
computed in scaled image coordinates whose longest side is capped at
640 pixels (hereafter \emph{geometric pixels}), with consistently
scaled intrinsics. Features are extracted at input-image resolution
and mapped by $x^{\mathrm{geo}}=S_v x^{\mathrm{in}}$, where
$S_v=\operatorname{diag}(W_v^{\mathrm{geo}}/W_v^{\mathrm{in}},
H_v^{\mathrm{geo}}/H_v^{\mathrm{in}})$.
Rendering contributions are sampled at the nearest raster pixel,
whereas camera rays and reprojection residuals retain floating-point
coordinates. We extract up to 2,048 unit-normalized, 256-dimensional SuperPoint
features per training view, keeping only observations whose point of
maximum Gaussian density along the viewing ray is finite and in front
of the camera. For each Gaussian $g$, we retain at most one such
observation per view by largest rendering contribution, forming its
candidate pool $\mathcal O_g$.

\noindent\textbf{Robust landmark estimation.}
Algorithm~\ref{alg:fit_landmark} estimates a persistent landmark from
each Gaussian's candidate pool $\mathcal O_g$. To generate candidate
3D hypotheses, we consider up to 512 pairs of unit world-space rays
$b_i,b_j$ (with ray angle $\arccos(|b_i^\top b_j|)$), sampling
without replacement with a per-Gaussian seed when needed. Each pair
with positive ray parameters and angle above $\theta_{\min}$
contributes the midpoint of its closest points.
The equal-weight fit to all rays supplies a further candidate when
the fit is finite and the smallest-to-largest eigenvalue ratio of
the normal matrix exceeds $10^{-12}$.

For scoring, $e_i(X)$ is the reprojection error in geometric pixels,
set to infinity for invalid projections or non-positive depths.
The support is $\mathcal S_g(X)=\{i\in\mathcal O_g:e_i(X)\le\tau\}$.
We write $\mathrm{Valid}(S)$ when $S$ spans at least three views
and contains a ray pair with angle above $\theta_{\min}$.
Initialization minimizes $E_g(X)=\sum_i\min((e_i(X)/\tau)^2,1)$,
retaining the earlier candidate on numerical ties. Local updates
are ranked lexicographically by $L_g(X)=(|\mathcal S_g(X)|,-c_g(X))$,
where $c_g(X)=\sum_i\min(e_i(X)/\tau,1)$. Both sums cover $\mathcal O_g$.

Each local fit uses unweighted reprojection least squares on $S$,
initialized at $X$, with at most 30 function evaluations. Starting
from $X$ on the fixed support $S$, this least-squares update does not
increase $E_g$ up to numerical tolerance.

\begin{algorithm}[!t]
\caption{Robust landmark estimation}
\label{alg:fit_landmark}
\footnotesize
\begin{algorithmic}[1]
\Require Pool $\mathcal O_g$, calibrated rays and descriptors $f_i$;
         $\tau=2$ geometric pixels, $\theta_{\min}=0.25^\circ$, $R=4$.
\Ensure Persistent landmark $(d_g,X_g)$ or $\varnothing$.
\State $\mathcal H_g \gets \Call{PairMidpoints}{\mathcal O_g,512,\theta_{\min}}$
\State $\mathcal H_g \gets \mathcal H_g \cup \Call{RayFit}{\mathcal O_g}$ \Comment{if valid}
\State $\mathcal H_g^{\mathrm{feas}} \gets \{Z\in\mathcal H_g:\mathrm{Valid}(\mathcal S_g(Z))\}$
\If{$\mathcal H_g^{\mathrm{feas}}=\varnothing$}
  \State \Return $\varnothing$
\EndIf
\State $X\gets\argmin_{Z\in\mathcal H_g^{\mathrm{feas}}} E_g(Z)$ \Comment{score the full pool}
\State $S\gets\mathcal S_g(X)$, $\mathcal T\gets\varnothing$ \Comment{supports already fitted}
\For{$r=1,\dots,R$}
  \If{$S\in\mathcal T$}
    \State \textbf{break}
  \EndIf
  \State $\mathcal T\gets\mathcal T\cup\{S\}$
  \State $X'\gets\Call{ReprojLS}{X,S}$ \Comment{fit on current support}
  \If{$X'$ is nonfinite \textbf{or} $L_g(X')\le_{\mathrm{lex}} L_g(X)$}
    \State \textbf{break} \Comment{stop if no improvement}
  \EndIf
  \State $X\gets X'$, $S\gets\mathcal S_g(X')$
\EndFor
\If{$\mathrm{Valid}(S)$}
  \State $\bar f\gets |S|^{-1}\sum_{i\in S} f_i$ \Comment{verified support}
  \If{$\|\bar f\|_2$ is finite and exceeds $10^{-12}$}
    \State \Return $(\bar f/\|\bar f\|_2,X)$
  \EndIf
\EndIf
\State \Return $\varnothing$
\end{algorithmic}
\end{algorithm}

\noindent\textbf{Query-to-map pose estimation.}
Each unit-normalized query SuperPoint descriptor at keypoint $u_k$ is
matched to its top-1 persistent landmark $j^\star(k)$ by cosine
similarity without ratio testing, mutual checking, or score
thresholding, yielding the 2D-3D correspondence $(u_k,X_{j^\star(k)})$. We estimate $T_0$ via
P3P within PoseLib's LO-RANSAC using progressive sampling and a
threshold of 4 geometric pixels. Initialization fails if fewer than
four correspondences or inliers exist or if the estimated pose is
invalid, in which case pose refinement is skipped.

\subsection{Pose Refinement Details}
\label{app:query_refinement}

\noindent\textbf{Virtual references and matching.}
A center view rendered at $T_0$ in the 640-capped geometric
resolution provides the $\alpha$-weighted median depth
$z_{\mathrm{med}}$ over pixels with finite positive depth and
accumulated $\alpha\ge 0.5$. Four virtual references share the
orientation of $T_0$ and translate symmetrically along the local
horizontal and vertical camera axes with camera-frame offsets
$(\pm b_x,0,0)$ and $(0,\pm b_y,0)$,
where $b_x=\Delta_{\mathrm{disp}}z_{\mathrm{med}}/f_x^{\mathrm{geo}}$
and $b_y=\Delta_{\mathrm{disp}}z_{\mathrm{med}}/f_y^{\mathrm{geo}}$
use the default target disparity $\Delta_{\mathrm{disp}}=16$ and
focal lengths in geometric pixels. These four offset views are rendered at the input
query RGB resolution with the corresponding input-resolution intrinsics; only
these offset views contribute matches, while the center view supplies
depth scale. From each offset reference, we extract up to 2,048
SuperPoint features, retaining keypoints with valid rendered support
($\alpha\ge 0.5$ and finite positive depth at every pixel of its
3$\times$3 neighborhood), and match them against the full query
feature set using LightGlue. We retain references with at least 16
matches; tracks group matches sharing a query keypoint and require at
least two reference views.

\noindent\textbf{Joint 2D adjustment and ray fitting.}
We extract frozen ImageNet-pretrained VGG16 \texttt{conv1\_2}
features (before ReLU) at the input-image resolution on the query and
offset references, $\ell_2$-normalizing each per-pixel feature vector
across channels and re-normalizing after bicubic subpixel sampling.
Match identities and LightGlue scores $s_{kr}$ remain fixed.
In Eq.~\eqref{eq:featuremetric_adjustment}, we use the Cauchy loss
$\rho_f(\zeta)=a^2\log(1+\zeta/a^2)$ with $a=0.25$, the displacement
penalty
\begin{equation}
P_k=\frac{\|S_q(u-u_k)\|_2^2}{2\sigma_a^2}
+\frac{\sum_{r\in\mathcal R_k}\|S_q(v_r-v_{kr})\|_2^2}
{2\sigma_a^2|\mathcal R_k|},
\label{eq:app_displacement_penalty}
\end{equation}
where $S_q$ maps input-image pixels to geometric pixels for both the
query and query-resolution references
(Sec.~\ref{app:persistent_details}), and, for track $k$, the
regularization weight
$\lambda_{\mathrm{reg}}=\lambda a^2\sum_{r\in\mathcal R_k}s_{kr}$
with $\lambda=0.03$ and $\sigma_a=1$ geometric pixel.
A damped Gauss--Newton solver runs for at most ten iterations,
accepting finite cost-nonincreasing updates, while keeping each
adjusted keypoint within four input-image pixels per axis of its
initial location and inside image bounds.

For each unit world-space reference ray $b_{kr}$ and camera center
$C_r$, let $P_{kr}=\mathbf I_3-b_{kr}b_{kr}^{\top}$. The equal-weight ray fit
in Eq.~\eqref{eq:reference_ray_fitting} solves the normal equations
\begin{equation}
\left(\sum_{r\in\mathcal R_k}P_{kr}\right)Y_k
=\sum_{r\in\mathcal R_k}P_{kr}C_r,
\label{eq:app_ray_normal_equations}
\end{equation}
requiring a finite solution, a smallest-to-largest eigenvalue ratio
of the normal matrix exceeding $10^{-12}$, and positive depths in all
supporting references and the query camera at $T_0$. We first apply
Eq.~\eqref{eq:app_ray_normal_equations} before 2D adjustment to
filter geometrically valid tracks and compute initial 3D coordinates,
then refit from the adjusted reference keypoints; if adjustment or
refitting fails, the track reverts to its initial 2D measurements and
initial 3D coordinate.

\noindent\textbf{Pose-only optimization and fallback.}
Given a valid initial pose $T_0$, refinement requires at least 16
valid tracks and at least one valid reference along each translation
axis (a condition on the active reference set, not on each individual
track). We optimize only the query pose over the fixed
query-conditioned correspondences $\mathcal C_q$ (excluding
persistent-map correspondences), using the radial Cauchy loss
$\rho_p(\zeta)=c^2\log(1+\zeta/c^2)$ with $c=2$ geometric pixels in
Eq.~\eqref{eq:pose_refinement}. The local world-to-camera update is
$T(\eta)=\exp(-\xi(\eta)^\wedge)T_0$, where
$\eta=(\omega,\nu)$ with $\omega,\nu\in\mathbb R^3$,
$\xi(\eta)=(\omega,z_{\mathrm{med}}\nu)$, and
$(\cdot)^\wedge:\mathbb R^6\to\mathfrak{se}(3)$.
Each rotation tangent component is bounded by 2$^\circ$ and each
normalized translation component by $2\max(b_x,b_y)/z_{\mathrm{med}}$
(\ie, $2\max(b_x,b_y)$ for each component of $z_{\mathrm{med}}\nu$).
A bounded trust-region solver allows at most 100 function
evaluations; if support is insufficient, a required projection is
invalid, or no finite cost-nonincreasing update is obtained, the
method returns $T_0$.

\section{Additional Localization Results}
\label{app:localization_results}
Table~\ref{tab:twelve_comparison} reports complete per-scene median
translation and rotation errors across all twelve scenes of
12Scenes, complementing the summary in Table~\ref{tab:twelve}.
Overall, ObsGS-Loc maintains consistently low pose errors across the
benchmark, achieving a scene-averaged error of
0.3\,cm/0.13$^\circ$.

Tables~\ref{tab:seven_recall}--\ref{tab:cambridge_recall} report
per-scene localization recall for ObsGS-Loc on 7Scenes, 12Scenes,
and Cambridge Landmarks, complementing the dataset-level summary in
Table~\ref{tab:recall}. For Cambridge Landmarks
(Table~\ref{tab:cambridge_recall}), we additionally include the
stricter [10/5] threshold alongside [50/5] and [15/5].

\begin{table*}[tp]
  \centering
  \captionsetup{font=small,labelfont=normalfont,textfont=normalfont}
  \caption{\textbf{Per-scene localization results on 12Scenes.}
  We report median translation and rotation errors (cm/$^\circ$)
  for each scene. Avg.\ denotes the unweighted mean over available
  scenes. Dashes indicate unreported results.
  The best and second-best results are \textbf{bold} and
  \underline{underlined}, respectively.}
  \label{tab:twelve_comparison}
  \begingroup
  \normalfont\footnotesize
  \setlength{\tabcolsep}{2pt}
  \renewcommand{\arraystretch}{1.12}
  \resizebox{\textwidth}{!}{%
  \begin{tabular}{@{}cl*{13}{c}@{}}
    \toprule
    & \multirow{2}{*}{Methods}
    & \multicolumn{2}{c}{Apartment 1}
    & \multicolumn{4}{c}{Apartment 2}
    & \multicolumn{4}{c}{Office 1}
    & \multicolumn{2}{c}{Office 2}
    & \multirow{2}{*}{Avg.$\downarrow$} \\
    \cmidrule(lr){3-4}\cmidrule(lr){5-8}\cmidrule(lr){9-12}\cmidrule(lr){13-14}
    & & kitchen & living & bed & kitchen & living & luke
      & gates362 & gates381 & lounge & manolis & 5a & 5b & \\
    \midrule
    \multirow{6}{*}{\rotatebox[origin=c]{90}{Regression}} & Marepo~\cite{chen2024marepo} & 1.9/1.2 & 1.7/0.9 & 2.0/1.0 & 2.1/1.1 & 1.8/0.9 & 2.3/1.3 & 1.7/0.9 & 2.4/1.2 & 1.9/1.0 & 1.9/0.9 & 2.0/0.9 & 2.9/1.1 & 2.1/1.04 \\
     & SCRNet~\cite{li2020hierarchical} & 2.3/1.3 & 2.4/0.8 & 3.3/1.5 & 2.1/1.0 & 4.2/1.8 & 4.4/1.4 & 2.6/0.8 & 3.4/1.4 & 2.7/0.9 & 1.8/1.0 & 3.6/1.5 & 3.4/1.2 & 3.0/1.22 \\
     & SCRNet-ID~\cite{ng2021reassessing} & 2.6/1.4 & 2.0/0.8 & 2.0/0.8 & 1.8/0.9 & 3.0/1.2 & 3.7/1.3 & 2.1/1.0 & 2.9/1.2 & 3.4/1.1 & 2.6/1.2 & 3.3/1.2 & 3.8/1.3 & 2.8/1.12 \\
     & ACE~\cite{brachmann2023ace} & 0.53/0.27 & 0.60/0.19 & 0.49/0.20 & 0.63/0.26 & 0.59/0.23 & 0.76/0.27 & 0.69/0.22 & 0.81/0.32 & 0.84/0.21 & 0.76/0.28 & 0.86/0.33 & 0.82/0.28 & 0.7/0.26 \\
     & GLACE~\cite{wang2024glace} & 0.49/0.27 & 0.59/0.19 & 0.49/0.22 & 0.58/0.27 & 0.60/0.24 & 0.69/0.31 & 0.67/0.22 & 0.72/0.28 & 0.67/0.20 & 0.65/0.28 & 0.79/0.31 & 0.80/0.25 & 0.7/0.25 \\
     & NeRF-SCR~\cite{chen2024nerfscr} & 0.9/0.5 & 2.1/0.6 & 1.6/0.7 & 1.2/0.5 & 2.0/0.8 & 2.6/1.0 & 2.0/0.8 & 2.7/1.2 & 1.8/0.6 & 1.6/0.7 & 2.5/0.9 & 2.6/0.8 & 2.0/0.76 \\
    \midrule
    \multirow{10}{*}{\rotatebox[origin=c]{90}{Render}} & PNeRFLoc~\cite{zhao2024pnerfloc} & 1.0/0.6 & 1.5/0.5 & 1.2/0.5 & 0.8/0.4 & 1.4/0.5 & 8.1/3.3 & 1.6/0.7 & 8.7/3.2 & 2.3/0.8 & 1.1/0.5 & -- & 2.8/0.9 & 2.8/1.08 \\
     & SplatLoc~\cite{zhai2025splatloc} & 0.8/0.4 & 1.1/0.4 & 1.2/0.5 & 1.0/0.5 & 1.2/0.5 & 1.5/0.6 & 1.1/0.5 & 1.2/0.5 & 1.6/0.5 & 1.1/0.5 & 1.4/0.6 & 1.5/0.5 & 1.2/0.50 \\
     & GSplatLoc~\cite{sidorov2025gsplatloc} & 1.31/0.24 & 0.68/0.21 & 1.42/0.24 & 0.67/0.26 & 0.54/0.19 & 1.84/0.31 & 1.82/0.26 & 1.99/0.26 & 0.64/0.22 & 0.78/0.27 & 3.66/0.37 & 0.94/0.27 & 1.4/0.26 \\
     & GSFFs-PR Feature~\cite{pietrantoni2025gsffs} & 0.3/0.20 & 0.3/0.18 & 0.4/0.17 & 0.7/0.42 & 0.4/0.21 & 0.6/0.27 & 0.5/0.23 & 0.5/0.27 & 0.8/0.29 & 0.5/0.22 & 0.9/0.41 & 1.1/0.41 & 0.6/0.27 \\
     & Marepo+GS-CPR~\cite{liu2025gscpr} & 0.67/0.35 & 0.40/0.19 & 0.41/0.21 & 0.45/0.25 & 0.59/0.25 & 1.04/0.45 & 0.86/0.35 & 0.52/0.26 & 0.76/0.20 & 0.48/0.22 & 0.69/0.27 & 0.99/0.28 & 0.7/0.28 \\
     & ACE+GS-CPR~\cite{liu2025gscpr} & 0.46/0.22 & 0.44/0.17 & 0.44/0.18 & 0.40/0.19 & 0.50/0.20 & 0.64/0.27 & 0.57/0.20 & 0.56/0.24 & 0.71/0.21 & 0.51/0.20 & 0.68/0.27 & 0.57/0.19 & 0.5/0.21 \\
     & STDLoc~\cite{huang2025stdloc} & \underline{0.26}/\underline{0.17} & 0.36/0.17 & 0.31/0.16 & \underline{0.28}/0.18 & 0.31/\underline{0.13} & 0.49/0.20 & 0.40/0.14 & 0.36/0.17 & 0.47/0.15 & 0.34/0.17 & 0.58/0.24 & 0.57/0.22 & \underline{0.4}/0.18 \\
     & ULF-Loc~\cite{gu2026ulfloc} & 0.29/0.19 & \underline{0.29}/0.14 & 0.29/\underline{0.12} & \textbf{0.25}/\underline{0.17} & \underline{0.26}/\textbf{0.12} & \textbf{0.41}/\underline{0.17} & 0.35/0.14 & \underline{0.31}/\underline{0.14} & \underline{0.43}/\underline{0.13} & \underline{0.32}/0.15 & 0.47/\underline{0.22} & 0.38/0.16 & \textbf{0.3}/0.15 \\
     & SplatHLoc~\cite{tao2026splathloc} & 0.29/0.18 & \textbf{0.25}/\underline{0.12} & \textbf{0.24}/\textbf{0.11} & \textbf{0.25}/\underline{0.17} & \textbf{0.25}/\textbf{0.12} & \underline{0.45}/0.18 & \textbf{0.32}/\underline{0.13} & \textbf{0.30}/\textbf{0.13} & 0.48/0.14 & \underline{0.32}/\textbf{0.13} & \underline{0.37}/\textbf{0.16} & \underline{0.36}/\underline{0.14} & \textbf{0.3}/\underline{0.14} \\
     & \textbf{ObsGS-Loc (Ours)} & \textbf{0.22}/\textbf{0.14} & \textbf{0.25}/\textbf{0.11} & \underline{0.26}/\textbf{0.11} & \textbf{0.25}/\textbf{0.16} & \textbf{0.25}/\textbf{0.12} & \textbf{0.41}/\textbf{0.15} & \underline{0.34}/\textbf{0.12} & \textbf{0.30}/\textbf{0.13} & \textbf{0.39}/\textbf{0.12} & \textbf{0.30}/\underline{0.14} & \textbf{0.35}/\textbf{0.16} & \textbf{0.32}/\textbf{0.13} & \textbf{0.3}/\textbf{0.13} \\
    \bottomrule
  \end{tabular}}
  \endgroup
\end{table*}

\begin{table*}[tp]
  \centering
  \captionsetup{font=small,labelfont=normalfont,textfont=normalfont}
  \caption{\textbf{Per-scene localization recall (\%) of ObsGS-Loc on 7Scenes.}
  $[a/b]$ denotes thresholds of $a$\,cm for translation and $b^\circ$
  for rotation. Results cover 17,000 queries; Avg.\ denotes the
  unweighted mean across seven scenes.}
  \label{tab:seven_recall}
  \begingroup
  \normalfont\footnotesize
  \setlength{\tabcolsep}{3pt}
  \renewcommand{\arraystretch}{1.12}
  \begin{tabular*}{\textwidth}{@{\extracolsep{\fill}}l*{8}{c}@{}}
    \toprule
    Threshold & Chess & Fire & Heads & Office & Pumpkin & RedKitchen & Stairs & Avg.$\uparrow$ \\
    \midrule
    {[5/5]} & 100.00 & 99.85 & 99.70 & 100.00 & 100.00 & 100.00 & 98.40 & 99.71 \\
    {[2/2]} & 100.00 & 99.30 & 95.40 & 97.23 & 98.05 & 99.46 & 87.70 & 96.73 \\
    {[1/1]} & 99.15 & 90.70 & 91.70 & 79.35 & 77.60 & 92.46 & 58.50 & 84.21 \\
    \bottomrule
  \end{tabular*}
  \endgroup
\end{table*}

\begin{table*}[tp]
  \centering
  \captionsetup{font=small,labelfont=normalfont,textfont=normalfont}
  \caption{\textbf{Per-scene localization recall (\%) of ObsGS-Loc on 12Scenes.}
  $[a/b]$ denotes thresholds of $a$\,cm for translation and $b^\circ$
  for rotation. Results cover 5,782 queries; Avg.\ denotes the
  unweighted mean across twelve scenes.}
  \label{tab:twelve_recall}
  \begingroup
  \normalfont\footnotesize
  \setlength{\tabcolsep}{1.5pt}
  \renewcommand{\arraystretch}{1.12}
  \begin{tabular*}{\textwidth}{@{\extracolsep{\fill}}l*{13}{c}@{}}
    \toprule
    \multirow{2}{*}{Threshold}
      & \multicolumn{2}{c}{Apartment 1}
      & \multicolumn{4}{c}{Apartment 2}
      & \multicolumn{4}{c}{Office 1}
      & \multicolumn{2}{c}{Office 2}
      & \multirow{2}{*}{Avg.$\uparrow$} \\
    \cmidrule(lr){2-3}\cmidrule(lr){4-7}\cmidrule(lr){8-11}\cmidrule(lr){12-13}
      & kitchen & living & bed & kitchen & living & luke
      & gates362 & gates381 & lounge & manolis & 5a & 5b & \\
    \midrule
    {[5/5]} & 100.00 & 100.00 & 100.00 & 99.13 & 100.00 & 99.84 & 100.00 & 100.00 & 99.69 & 100.00 & 98.79 & 100.00 & 99.79 \\
    {[2/2]} & 100.00 & 99.80 & 100.00 & 99.13 & 99.72 & 99.36 & 100.00 & 100.00 & 99.69 & 100.00 & 97.59 & 99.75 & 99.59 \\
    {[1/1]} & 100.00 & 99.39 & 97.95 & 99.13 & 96.94 & 92.95 & 97.15 & 99.15 & 91.74 & 99.63 & 92.76 & 95.80 & 96.88 \\
    \bottomrule
  \end{tabular*}
  \endgroup
\end{table*}

\begin{table*}[tp]
  \centering
  \captionsetup{font=small,labelfont=normalfont,textfont=normalfont}
  \caption{\textbf{Per-scene localization recall (\%) of ObsGS-Loc on Cambridge Landmarks.}
  $[a/b]$ denotes thresholds of $a$\,cm for translation and $b^\circ$
  for rotation. Results cover 1,918 queries; Avg.\ denotes the
  unweighted mean across five scenes.}
  \label{tab:cambridge_recall}
  \begingroup
  \normalfont\footnotesize
  \setlength{\tabcolsep}{3pt}
  \renewcommand{\arraystretch}{1.12}
  \begin{tabular*}{\textwidth}{@{\extracolsep{\fill}}l*{6}{c}@{}}
    \toprule
    Threshold & GreatCourt & KingsCollege & OldHospital & ShopFacade & StMarysChurch & Avg.$\uparrow$ \\
    \midrule
    {[50/5]} & 93.16 & 98.54 & 91.21 & 98.06 & 99.81 & 96.16 \\
    {[15/5]} & 78.55 & 60.64 & 62.09 & 98.06 & 96.42 & 79.15 \\
    {[10/5]} & 62.89 & 38.78 & 50.00 & 96.12 & 91.13 & 67.78 \\
    \bottomrule
  \end{tabular*}
  \endgroup
\end{table*}

\section{Additional Analysis Details}
\label{app:analysis}

\subsection{Pose Initialization Analysis}
\label{app:landmark_analysis}

\noindent\textbf{Spatial visualization.}
For the Office training view in Fig.~\ref{fig:landmark_analysis}(a),
we display persistent landmarks inside the camera frustum whose
nearest raster pixel has accumulated opacity $\alpha\ge 0.5$ and
foreground transmittance $T_{\mathrm{front}}>0.3$ (computed over
Gaussians more than 2\,cm in front of the landmark along the camera
depth axis). Landmarks are colored by their displacement from
associated Gaussian centers, $\Delta_g=100\|X_g-\mu_g\|_2$ (cm),
where $\mu_g$ denotes the center of Gaussian $g$ in meters.
The logarithmic color scale is clipped to the 5th and 95th percentiles
of the full map. Visibility filtering is used solely to hide
occluded landmarks in this visualization.

\noindent\textbf{Fixed-match geometric consistency.}
Fig.~\ref{fig:landmark_analysis}(b) evaluates all raw top-1
query-to-map matches across the 17,000 queries on 7Scenes under
ground-truth poses, keeping query keypoints and landmark identities
fixed when comparing fitted coordinates $X_g$ against Gaussian
centers $\mu_g$. A match is consistent if the landmark projects with
positive depth and finite reprojection error within 2 geometric
pixels (invalid projections count as inconsistent), without
PnP-inlier or localization-success filtering. Landmarks are
partitioned into Small, Medium, and Large displacement groups by
scene-specific tertiles of $\Delta_g$ over the full valid map;
consistency rates are computed per scene and group, then averaged
equally across the seven scenes.

\begin{figure}[t]
  \centering
  \includegraphics[width=\linewidth]{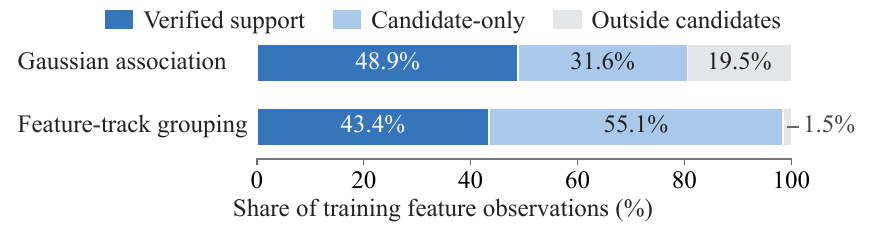}
  \caption{
    \textbf{Training-observation coverage on 7Scenes.}
    For each grouping strategy, training feature
    observations are partitioned into verified supports,
    candidate-only observations, and observations outside
    candidate pools. Percentages are computed within each
    scene and averaged equally across scenes.
  }
  \label{fig:association_analysis}
\end{figure}

\noindent\textbf{Landmark construction variants.}
Table~\ref{tab:persistent_ablation} evaluates three ablated variants
of persistent-map construction at pose initialization (without pose
refinement):
\begin{itemize}
  \item \emph{Feature-track grouping.}
  Unlike the short-baseline diagnostic tracks in
  Sec.~\ref{app:cross_scene_reprojection_consistency}, persistent-map
  construction requires broad coverage across sequences. We extract
  up to 2,048 SuperPoint features per training view and match pairs
  with LightGlue. Among views with optical-axis angle below
  45$^\circ$, we select up to 40 nearest neighbors overall and up to
  20 cross-sequence neighbors by camera-center Euclidean distance,
  taking their union with within-sequence pairs at temporal offsets
  of 1, 2, 4, $\ldots$, 128 frames. Matches with square-root Sampson
  error at most 4 geometric pixels (or rotation-only pixel transfer
  error at the same threshold for near-zero baselines) are greedily
  merged by confidence with at most one observation per view per
  track, retaining tracks of at least three views as candidate pools.
  Both grouping strategies use the same downstream estimation
  (Algorithm~\ref{alg:fit_landmark}) and validity checks without
  equalizing map sizes. As shown in Fig.~\ref{fig:association_analysis},
  feature-track grouping covers more training observations in
  candidate pools (98.5\% vs.\ 80.5\%), yet more fail geometric
  verification, yielding lower verified-support coverage (43.4\%
  vs.\ 48.9\%) and lower initialization R@1 in
  Table~\ref{tab:persistent_ablation} (67.7\% vs.\ 72.6\%).

  \item \emph{Gaussian-center coordinates.}
  We replace only the landmark coordinates $X_g$ with their
  associated Gaussian centers $\mu_g$, keeping landmark identities,
  descriptors, and query matches fixed before rerunning PnP.

  \item \emph{Full-pool landmark estimation.}
  Instead of selecting and iteratively refitting on inlier supports,
  we initialize each coordinate by equal-weight ray fitting and
  refine it by unweighted reprojection least squares over the entire
  candidate pool $\mathcal O_g$, while averaging and
  $\ell_2$-normalizing all descriptors in $\mathcal O_g$. We then
  apply the same final validity checks
  (Sec.~\ref{app:persistent_details}) to filter the resulting
  landmarks before query-to-map matching.
\end{itemize}

\subsection{Pose Refinement Analysis}
\label{app:refinement_ablations}

\noindent\textbf{Query-conditioned correspondences.}
For Fig.~\ref{fig:additional_correspondences}, we first construct the
full query-conditioned correspondence set
$\mathcal C_q=\{(\hat u_k,Y_k)\}_{k\in\mathcal V}$ before
subsampling. Let $\mathcal I_0$ denote the set of query feature
indices identified as PnP inliers at $T_0$. Retained tracks in
$\mathcal C_q$ whose query index lies in $\mathcal I_0$ form the core
set, and the remaining tracks form the additional set. Each
configuration keeps all core tracks and adds 0\%, 25\%, 50\%, 75\%,
or 100\% of the additional set. For each query, we sample nested subsets of the additional set
(rounding subset sizes down) and independently refine the pose from
the same $T_0$ with fixed $(\hat u_k,Y_k)$ and identical solver
settings.

For the correspondence counts reported in
Sec.~\ref{sec:analysis_refinement} (354 additional correspondences
per query on 7Scenes, with 188 consistent under ground-truth poses),
we evaluate the full additional set before subsampling. A
correspondence $(\hat u_k,Y_k)$ is considered consistent if $Y_k$
projects into the query view under the ground-truth pose with
positive depth and a finite reprojection error within 2 geometric
pixels. Counts are averaged over all queries in each scene (treating
queries that exit before 2D adjustment due to insufficient support
as zeros) and then averaged equally across the seven scenes.

\noindent\textbf{Refinement variants.}
Table~\ref{tab:refinement_ablation} compares three pose-refinement
ablations on 7Scenes using the same persistent map, initial poses
$T_0$, pose-refinement solver, and fallback rules:
\begin{itemize}
  \item \emph{Initial-inlier tracks only.}
  Corresponding to the 0\% setting in
  Fig.~\ref{fig:additional_correspondences}, this variant refines
  the pose using only the core tracks in $\mathcal C_q$ whose query
  indices belong to the initial PnP inlier set $\mathcal I_0$.
  \item \emph{Rendered-depth lifting.}
  For each retained track $k\in\mathcal V$, we bilinearly sample the
  $\alpha$-normalized expected camera-$z$ depth at each adjusted
  reference keypoint $\hat v_{kr}$ ($r\in\mathcal R_k$),
  back-project it into world space, and average the resulting 3D
  points equally across $r\in\mathcal R_k$ to replace $Y_k$, while
  keeping track memberships, adjusted query keypoints $\hat u_k$,
  and solver settings unchanged.
  \item \emph{w/o joint 2D adjustment.}
  We omit featuremetric 2D adjustment and subsequent ray refitting,
  pairing the 3D coordinates fitted directly from the initial
  reference keypoints $\{v_{kr}\}_{r\in\mathcal R_k}$ via
  Eq.~\eqref{eq:app_ray_normal_equations} with the unadjusted query
  keypoints $u_k$.
\end{itemize}

\noindent\textbf{Target disparity sensitivity.}
We vary the target disparity
$\Delta_{\mathrm{disp}}\in\{8,12,16,20,24\}$ geometric pixels
($\Delta_{\mathrm{disp}}=16$ by default), which scales the
virtual-reference baseline offsets $(b_x,b_y)$ and the associated
translation trust-region bound in Sec.~\ref{app:query_refinement}
while keeping the persistent map, initial poses $T_0$, and all other
refinement settings fixed. As shown in
Table~\ref{tab:disparity_sensitivity}, performance remains stable
across the entire range on both benchmarks: scene-averaged results on
7Scenes vary within 0.50--0.51\,cm, 0.16$^\circ$, and
83.53\%--84.21\% R@1, while those on Cambridge Landmarks vary within
6.84--7.00\,cm, 0.11$^\circ$, and 78.95\%--79.26\%
Recall@15\,cm/5$^\circ$.

\begin{table*}[t]
  \centering
  \captionsetup{font=small,labelfont=normalfont,textfont=normalfont}
  \caption{\textbf{Sensitivity to target disparity $\Delta_{\mathrm{disp}}$ for virtual-reference placement.}
  Each entry reports median translation error (cm), median rotation
  error ($^\circ$), and pose recall (\%), with Recall@1\,cm/1$^\circ$ on
  7Scenes and Recall@15\,cm/5$^\circ$ on Cambridge Landmarks.
  \textsuperscript{*} denotes the default setting
  ($\Delta_{\mathrm{disp}}=16$), and Avg.\ is the unweighted mean across
  scenes in each benchmark.}
  \label{tab:disparity_sensitivity}

  \begingroup
  \normalfont\footnotesize
  \setlength{\tabcolsep}{3pt}
  \renewcommand{\arraystretch}{1.05}

  \begin{tabular*}{\textwidth}{@{\extracolsep{\fill}}lccccc@{}}
    \toprule
    \multirow{2}{*}{Scene} & \multicolumn{5}{c}{Target disparity $\Delta_{\mathrm{disp}}$ (geometric px)} \\
    \cmidrule(lr){2-6}
    & 8 & 12 & 16\textsuperscript{*} & 20 & 24 \\
    \midrule
    \multicolumn{6}{@{}l}{\emph{(a) 7Scenes: translation (cm) / rotation ($^\circ$) / Recall@1\,cm/1$^\circ$ (\%)}} \\
    Chess
      & 0.26/0.08/99.30
      & 0.26/0.08/99.15
      & 0.26/0.08/99.15
      & 0.26/0.08/99.30
      & 0.26/0.08/99.10 \\
    Fire
      & 0.44/0.19/91.25
      & 0.44/0.19/90.45
      & 0.43/0.19/90.70
      & 0.44/0.19/90.10
      & 0.44/0.19/89.80 \\
    Heads
      & 0.30/0.19/91.80
      & 0.30/0.19/91.90
      & 0.29/0.20/91.70
      & 0.29/0.20/91.90
      & 0.30/0.20/91.40 \\
    Office
      & 0.61/0.16/78.78
      & 0.62/0.16/79.28
      & 0.61/0.16/79.35
      & 0.62/0.16/79.58
      & 0.61/0.16/78.95 \\
    Pumpkin
      & 0.61/0.14/76.05
      & 0.59/0.14/77.45
      & 0.60/0.14/77.60
      & 0.60/0.14/77.30
      & 0.60/0.15/76.85 \\
    RedKitchen
      & 0.45/0.11/91.80
      & 0.45/0.11/91.82
      & 0.44/0.11/92.46
      & 0.44/0.11/92.30
      & 0.43/0.11/92.62 \\
    Stairs
      & 0.90/0.26/55.70
      & 0.87/0.25/58.80
      & 0.89/0.26/58.50
      & 0.88/0.26/58.50
      & 0.89/0.26/57.90 \\
    \cmidrule(lr){1-6}
    Avg.
      & 0.51/0.16/83.53
      & 0.50/0.16/84.12
      & 0.50/0.16/84.21
      & 0.50/0.16/84.14
      & 0.50/0.16/83.80 \\
    \midrule
    \multicolumn{6}{@{}l}{\emph{(b) Cambridge Landmarks: translation (cm) / rotation ($^\circ$) / Recall@15\,cm/5$^\circ$ (\%)}} \\
    GreatCourt
      & 7.49/0.04/78.82
      & 7.49/0.04/78.68
      & 7.50/0.04/78.55
      & 7.61/0.04/78.03
      & 7.57/0.04/78.42 \\
    KingsCollege
      & 12.43/0.12/60.64
      & 12.75/0.12/60.64
      & 12.73/0.12/60.64
      & 12.44/0.12/60.64
      & 12.55/0.12/60.93 \\
    OldHospital
      & 9.55/0.19/60.99
      & 10.03/0.19/62.09
      & 9.51/0.19/62.09
      & 9.48/0.19/62.09
      & 9.54/0.19/62.64 \\
    ShopFacade
      & 1.96/0.10/98.06
      & 1.98/0.10/98.06
      & 1.94/0.10/98.06
      & 2.00/0.10/98.06
      & 1.93/0.10/98.06 \\
    StMarysChurch
      & 2.78/0.09/96.23
      & 2.75/0.09/96.23
      & 2.65/0.09/96.42
      & 2.68/0.09/96.23
      & 2.77/0.09/96.23 \\
    \cmidrule(lr){1-6}
    Avg.
      & 6.84/0.11/78.95
      & 7.00/0.11/79.14
      & 6.87/0.11/79.15
      & 6.84/0.11/79.01
      & 6.87/0.11/79.26 \\
    \bottomrule
  \end{tabular*}
  \endgroup
\end{table*}

\subsection{Persistent-Map Capacity Analysis}
\label{app:map_capacity}

\noindent\textbf{Persistent-map selection.}
For Fig.~\ref{fig:map_capacity}, we rank the valid persistent
landmarks $\mathcal G_{\mathrm{valid}}$ using a monotone submodular
coverage objective.
Each training image is partitioned into a 16$\times$12 grid. For each
$g\in\mathcal G_{\mathrm{valid}}$, $a_{gvc}$ equals the rendering
contribution $a_{ig}$ from Eq.~\eqref{eq:rendering_association} if
$\mathcal O_g$ contains an observation $i$
in cell $c$ of training view $v$, and 0 otherwise.
For a selected subset $S\subseteq\mathcal G_{\mathrm{valid}}$, we define
\begin{equation}
\begin{aligned}
r_{vc}(S)
&=\frac{\sum_{g\in S}a_{gvc}}
        {\sum_{g\in\mathcal G_{\mathrm{valid}}}a_{gvc}},\\
F(S)
&=\frac{1}{|\mathcal V_+|}
\sum_{v\in\mathcal V_+}
\frac{1}{|\mathcal C_v|}
\sum_{c\in\mathcal C_v}\sqrt{r_{vc}(S)},
\end{aligned}
\end{equation}
where
$\mathcal C_v=\{c\mid\sum_{g\in\mathcal G_{\mathrm{valid}}}a_{gvc}>0\}$
and $\mathcal V_+=\{v\mid\mathcal C_v\neq\emptyset\}$.
A deterministic lazy-greedy procedure iteratively adds the landmark
maximizing the marginal gain $F(S\cup\{g\})-F(S)$, breaking ties by
associated-view count, total contribution, and Gaussian ID.
Fixed budgets of 1k, 5k, 10k, 20k, and 30k take nested prefixes of
this ranking, whereas Full retains all valid landmarks
($|\mathcal G_{\mathrm{valid}}|$, averaging 68.7k per scene on 7Scenes).

Across reduced budgets, the coordinates and descriptors of retained
landmarks as well as the underlying RGB 3DGS model remain unchanged.
For each budget, we rerun query-to-map matching and pose
initialization to obtain its initial pose $T_0$, and then perform
query-conditioned correspondence construction and pose refinement
independently from that $T_0$. The Full setting uses the standard
full-map predictions.

\noindent\textbf{Landmark-count comparison.}
In Table~\ref{tab:comparison_map}, landmark counts measure the stored
descriptor-coordinate entries used for query-to-map matching under
each method's native map representation (including any zero-descriptor
entries retained by the native implementation).
Specifically, ULF-Loc stores 20k entries per scene, whereas
SplitGS-Loc's 32,768 parent groups expand to 89.4k entries per scene
on average.
These counts reflect persistent matching-map size rather than total
system storage (which additionally includes the underlying 3DGS scene
model) or overall computational cost.

\section{Runtime and Efficiency}
\label{app:runtime}
Table~\ref{tab:runtime} breaks down the offline persistent-map
construction and online per-query localization costs on 7Scenes.
Offline construction excludes RGB 3DGS training and is dominated by
observation association and robust landmark estimation. Online timings
are measured per query (batch size 1) on a single RTX 4090 GPU with
pre-decoded RGB images and resident models, where query-conditioned
refinement accounts for most of the latency (primarily virtual-reference
rendering, matching, and joint 2D adjustment).

For persistent-map storage (Sec.~\ref{sec:capacity}), each retained
landmark stores three tensors: its $\ell_2$-normalized 256-D
SuperPoint descriptor (\texttt{float32}, 1,024\,B), 3D world
coordinate (\texttt{float32}, 12\,B), and associated Gaussian ID
(\texttt{int64}, 8\,B), totaling 1,044\,B per landmark. In decimal
megabytes ($10^6$\,B), the payload averages 71.7\,MB per scene for
Full (68.7k landmarks on average), 20.9\,MB at 20k, and 1.0\,MB at 1k,
separate from the frozen RGB 3DGS model.

\begin{table}[!tb]
  \centering
  \captionsetup{
    font=small,
    labelfont=normalfont,
    textfont=normalfont
  }
  \caption{\textbf{Runtime breakdown on 7Scenes.}
  Construction averages seven scenes, excluding 3DGS training.
  Online times are measured on an RTX 4090 with pre-decoded images and
  resident models. Totals are computed before rounding.}
  \label{tab:runtime}
  \begingroup
  \footnotesize
  \setlength{\tabcolsep}{5pt}
  \renewcommand{\arraystretch}{1.0}
  \begin{tabular*}{\columnwidth}
    {@{\extracolsep{\fill}}lr@{}}
    \toprule
    Stage & Time \\
    \midrule
    \multicolumn{2}{@{}l}{
      \emph{Scene-level construction (s/scene)}} \\
    Persistent landmark construction & 348.1 \\
    \quad Observation association & 149.0 \\
    \quad Robust landmark estimation & 171.4 \\
    \quad Descriptor aggregation & 6.0 \\
    \quad Data preparation and map saving & 21.7 \\
    \midrule
    \multicolumn{2}{@{}l}{
      \emph{Per-query localization (ms/query)}} \\
    Pose initialization & 99.5 \\
    Query-conditioned refinement & 245.6 \\
    \quad Virtual references + matching & 108.6 \\
    \quad Initial track construction & 26.5 \\
    \quad Joint 2D adjustment + ray refitting & 69.1 \\
    \quad Pose-only optimization & 40.1 \\
    \quad Other overhead & 1.4 \\
    \midrule
    \textbf{Total per-query localization} &
      \textbf{345.1} \\
    \bottomrule
  \end{tabular*}
  \endgroup
\end{table}

\section{Spatial Error Visualization}
\label{app:spatial_error}
\begin{figure*}[p]
  \centering
  \captionsetup[subfigure]{justification=centering,singlelinecheck=false}
  \begin{subfigure}{\textwidth}
    \centering
    \includegraphics[width=0.91\textwidth]{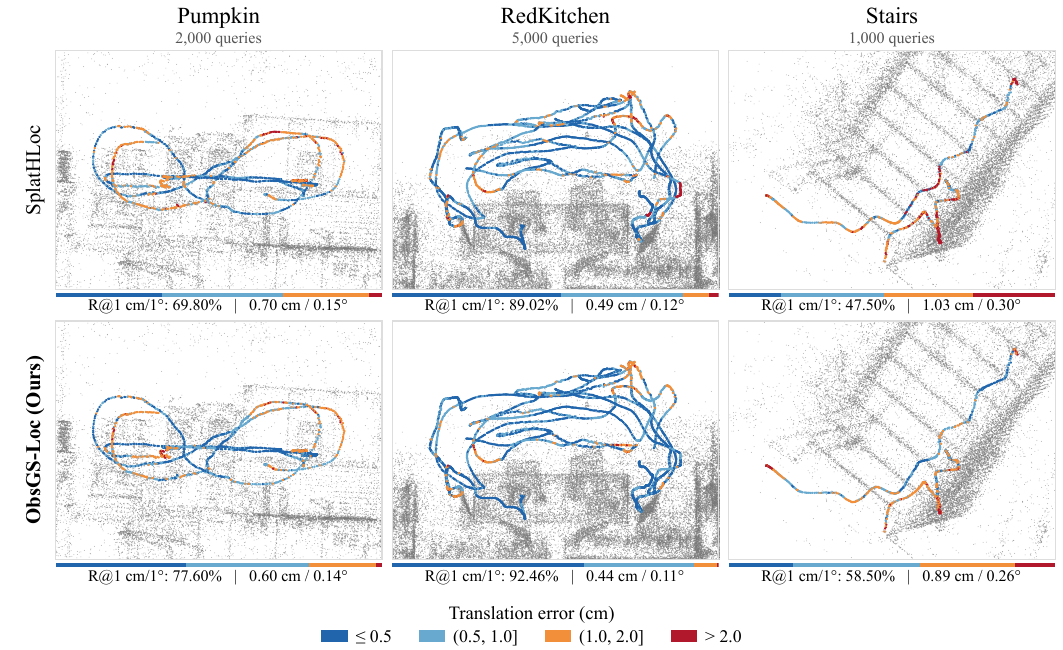}
    \caption{7Scenes (indoor)}
    \label{fig:supp_7scenes_tracks}
  \end{subfigure}
  \par\medskip
  \begin{subfigure}{\textwidth}
    \centering
    \includegraphics[width=0.91\textwidth]{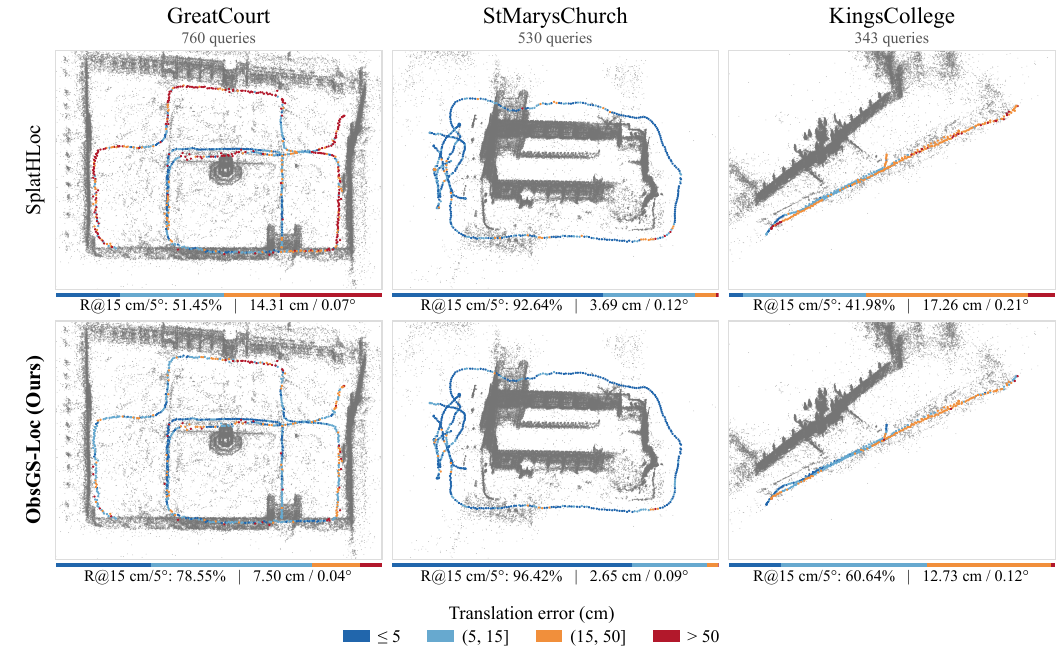}
    \caption{Cambridge Landmarks (outdoor)}
    \label{fig:supp_cambridge_tracks}
  \end{subfigure}
  \caption{\textbf{Spatial distribution of final translation errors on 7Scenes and Cambridge Landmarks.}
  Each query is plotted at its ground-truth camera center and colored by final translation error (cm) under SplatHLoc~\cite{tao2026splathloc} and ObsGS-Loc.
  The horizontal bar beneath each panel shows the fraction of queries falling into each error bin; panel labels report recall at 1\,cm/1$^\circ$ on 7Scenes and 15\,cm/5$^\circ$ on Cambridge Landmarks, together with median translation and rotation errors.}
  \label{fig:supp_spatial_error}
\end{figure*}

Fig.~\ref{fig:supp_spatial_error} compares the spatial distribution of
final translation errors between SplatHLoc~\cite{tao2026splathloc} and
ObsGS-Loc under the same 3DGS models on three representative indoor
scenes from 7Scenes (Pumpkin, RedKitchen, and Stairs) and the three
Cambridge Landmarks scenes with the most query images (GreatCourt,
StMarysChurch, and KingsCollege). Each query is plotted at its
ground-truth camera center and colored by final translation error,
with the horizontal bar beneath each panel showing the query share in
each error bin. Across both indoor and outdoor trajectories, ObsGS-Loc
reduces high-error segments and increases the fraction of low-error
queries.

\end{document}